\documentclass[twoside,11pt]{article}
\usepackage{amsmath,amsthm}
\let\originalproof\proof
\let\originalendproof\endproof
\PassOptionsToPackage{hyperfootnotes=false}{hyperref}
\usepackage[preprint]{jmlr2e}
\let\proof\originalproof
\let\endproof\originalendproof
\usepackage[T1]{fontenc}
\usepackage[utf8]{inputenc}
\usepackage{lmodern}
\usepackage{mathtools,bm}
\usepackage{xcolor}
\usepackage{booktabs,tabularx,array,longtable}
\usepackage{microtype,placeins}
\hypersetup{hidelinks,pdftitle={Wasserstein Error Bounds for Gaussian Moment Closure in Finite Stochastic Neural Networks},pdfauthor={Mohammed El-Amine Azz, Emilio Porcu, Antonello Maruotti, Marcos López de Prado}}
\numberwithin{equation}{section}
\theoremstyle{definition}

\ShortHeadings{Wasserstein Bounds for Gaussian Moment Closure}{Azz et al.}
\firstpageno{1}
\newcommand{\E}{\mathbb E}
\newcommand{\R}{\mathbb R}
\newcommand{\N}{\mathcal N}
\newcommand{\W}{W_2}
\newcommand{\Cov}{\operatorname{Cov}}
\newcommand{\Var}{\operatorname{Var}}
\newcommand{\tr}{\operatorname{tr}}
\newcommand{\diag}{\operatorname{diag}}
\newcommand{\relu}{\operatorname{ReLU}}
\newcommand{\Law}{\mathcal L}
\newcommand{\bures}{d_{\mathrm B}}
\newcommand{\1}{\mathbf1}
\newcolumntype{Y}{>{\raggedright\arraybackslash}X}
\newcolumntype{P}[1]{>{\raggedright\arraybackslash}p{#1}}
\renewcommand{\arraystretch}{1.15}
\title{Wasserstein Error Bounds for Gaussian Moment Closure\\in Finite Stochastic Neural Networks}
\author{\name Mohammed El-Amine Azz\\
       \addr Department of Mathematics, Khalifa University\\
       Abu Dhabi, UAE
       \AND
       \name Emilio Porcu \thanks{Corresponding author.}\email emilio.porcu@ku.ac.ae\\
       \addr Department of Mathematics, Khalifa University\\
       Center for Biotechnology, Khalifa University\\
       Abu Dhabi, UAE
       \AND
       \name Antonello Maruotti\\
       \addr Department of Public Health and Epidemiology, Khalifa University\\
       Center for Biotechnology, Khalifa University\\
       Abu Dhabi, UAE\\
       Department of GEPLI, LUMSA University\\
       Rome, Italy
       \AND
       \name Marcos López de Prado\\
       \addr College of Engineering, Cornell University\\
       New York, United States\\
}
\begin{document}
\maketitle
\begin{abstract}%
Gaussian moment closure (GMC) provides a compact representation of uncertainty in finite stochastic neural networks through layerwise means and full covariances. We establish finite-network Wasserstein error bounds for independent Gaussian parameter blocks, allowing within-layer correlation and singular covariance. An orthogonal activation projection identifies the nonlinear and random-weight contributions to closure error, while Gaussian covariance transport sharpens the bound without changing the approximation. The analysis propagates through depth and numerical moment discrepancies. At fixed architecture, we prove second-order small-noise accuracy for bounded-curvature activations and ReLU networks with nonzero deterministic gate margins. Scalar constructions establish sharpness, and a complementary conditional covariance bound captures width averaging in identity layers. Controlled studies and regression tasks demonstrate the value of covariance preservation. On five classification data sets, GMC achieves 8.4--16.8-fold lower mean empirical raw-logit sliced-Wasserstein scores than validation-selected Adams grid-signature mixtures in our implementation, with 10.1--20.2-fold faster warm construction and 12.1--28.0-fold smaller retained representations. Full ten-dimensional empirical transport supports the same ordering. Compared with conditional Sobol mixtures, GMC offers comparable sliced fidelity with 9.2--16.1-fold faster construction and 193.7-fold lower retained storage. These results support full-covariance GMC as an efficient, theoretically grounded approach to finite-network distribution propagation.

\end{abstract}

\section{Introduction}\label{sec:introduction}
Gaussian parameter distributions do not generally produce Gaussian outputs in finite neural networks: rectification creates atoms and asymmetric support, while uncertain weights multiplying random activations create non-Gaussian tails. Gaussian moment closure (GMC) repeatedly replaces each propagated layer law by its moment-matched Gaussian, retaining a compact mean vector and full covariance. We analyze the distributional error discarded by this established approximation family.

For a Gaussian layer input, an orthogonal affine activation projection separates the output into a Gaussian vector and an uncorrelated centered residual. If their covariances are $K_0$ and $R$, respectively, Gaussian covariance transport gives
\[
 W_2^2\!\left(\Law(Y),\N(\E Y,K_0+R)\right)
 \leq\tr R+d_{\mathrm B}^2(K_0,K_0+R)\leq2\tr R.
\]
The residual contains both nonlinear activation variation and uncertain-weight interaction. The bound requires neither an inverse covariance nor independence between the residual and the Gaussian component. A depth recurrence separates local closure error, incoming-error amplification, and numerical moment discrepancies. Correlated parameter blocks, shared convolutional kernels, and consistent joint laws across inputs are included.

At fixed architecture, bounded activation curvature or nonzero deterministic ReLU margins give second-order accuracy in parameter standard deviation. Scalar examples attain this order, whereas a gate at its threshold has first-order error. A width-averaging construction approaches its moment Gaussian despite constant residual allowances. A complementary conditional covariance bound detects this mechanism for identity layers. Predictive-probability and decision conditions connect these distributional bounds to observables.

Controlled experiments test sharpness and depth propagation; regression isolates covariance preservation; five classification data sets compare fidelity and cost with signature, conditional-mixture, and sampling baselines. These comparisons condition on fitted parameter laws and assess forward approximation. Resolution studies distinguish empirical transport scores from population distances, and non-Gaussian scalar controls identify regimes favoring mixtures.

Sections~\ref{sec:notation}--\ref{sec:algorithm} develop GMC and its error recurrence. Sections~\ref{sec:useful-bounds}--\ref{sec:prediction} establish accuracy regimes, limitations, and predictive consequences. Section~\ref{sec:experiments} reports experiments; the appendices contain singular transport constructions, structured extensions, and reproducibility protocols.

\section{Related Work}\label{sec:related}
Gaussian propagation includes nonlinear Gaussian belief networks~\citep{frey1999}, probabilistic backpropagation~\citep{pbp2015}, assumed-density propagation~\citep{gast2018}, and analytic affine--ReLU--affine moments~\citep{bibi2018}. Deterministic variational inference retains full activation covariance and contracts weight covariance with activation second moments~\citep{wu2019}; \citet{wright2024} express activation covariance through a derivative series. With independent Gaussian parameters and exact activation moments, GMC agrees algebraically with this full-covariance family. Our contribution is its distributional error analysis. The ReLU covariance integral follows Price's identity~\citep{voigtlaender2021,plackett1954}.

\citet{kuang2026} study recursive moment matching in a fourth-order smooth test-function distance under smoothness and small-input-covariance assumptions. \citet{karvonen2026} use second-order Poincar\'e inequalities in nonlinear filtering to obtain $W_1$ bounds involving derivative moments and inverse output covariance. Our local $W_2$ bound permits globally Lipschitz activations, including ReLU, and singular covariance. Its small-parameter-uncertainty results require either bounded curvature or nonzero ReLU margins. Different metrics and scaling regimes preclude a general ordering of these guarantees.

The centered Stein--Bussgang projection decomposes a Gaussian activation into its linear predictor and uncorrelated distortion~\citep{demir2021bussgang}. Gaussian covariance transport is classical~\citep{dowson1982}. \citet{monchot2023} combine nonlinear-to-affine coupling and Gaussian transport for mixtures through fixed networks, adding the two distances by a triangle inequality. Here orthogonality makes their squared costs additive, and the stochastic-layer residual includes uncertain-weight interaction.

\citet{adams2026} approximate finite stochastic networks by mixtures using compression and finite signatures; we call their Algorithm~1 Adams GMM. Increasing mixture capacity permits refinement, whereas GMC retains one Gaussian and cannot eliminate closure error by improving moment integration alone. Gaussian-process limits~\citep{neal1996,lee2018,matthews2018} and quantitative random-field approximations~\citep{balasubramanian2024} concern width-dependent regimes. Our residual bounds hold at a given finite architecture and can miss width averaging; the conditional covariance bound controls this complementary mechanism.

\section{Notation and Preliminaries}\label{sec:notation}
We first specify the stochastic network model and the transport quantities used throughout the analysis.

\subsection{Network and Parameter Assumptions}
\label{sec:method}
Let $x\in\R^{d_0}$ be deterministic and consider
\begin{equation}
 Z_1=W_0x+b_0,\qquad Z_{k+1}=W_k\sigma_k(Z_k)+b_k,
 \quad k=1,\ldots,K.\label{eq:model}
\end{equation}
Throughout, $\operatorname{vec}$ stacks the columns of a matrix, and
$\relu(t)=t_+=\max\{t,0\}$. Here $Z_k\in\R^{d_k}$,
$W_k\in\R^{d_{k+1}\times d_k}$, and
$b_k\in\R^{d_{k+1}}$. The vector $(\operatorname{vec}W_k,b_k)$ is jointly
Gaussian, and the parameter vectors of distinct layers are mutually
independent. Within-layer correlations, singular covariance, and deterministic
parameters are allowed. Each $\sigma_k$ acts coordinatewise and is globally
$\ell_k$-Lipschitz. ReLU, identity, leaky ReLU, tanh, sigmoid, softplus,
and exact GELU are included; their constants are given in
Table~\ref{tab:activation-constants}. Flattened convolutional feature maps
use the same model with a structured weight matrix, as derived in
Appendix~\ref{sec:convolution}. SNN denotes a stochastic network with random parameters. For several
inputs, one shared parameter draw defines their joint output law.
Write $p_k=\Law(Z_k)$ for the exact network law and
$q_k=\N(m_k,C_k)$ for its GMC approximation. The mean $m_k$ has $d_k$
entries, and $C_k$ is a full $d_k\times d_k$ positive semidefinite covariance.

All laws have finite second moments: the initial law is Gaussian, $\|\sigma_k(z)\|\leq\ell_k\|z\|+\|\sigma_k(0)\|$, and independence of fresh Gaussian parameters propagates this property through both the network and GMC.

For a layer with input width $d$ and output width $r$, define the parameter
moments
\begin{align}
 M_{oi}&=\E W_{oi},\qquad \beta_o=\E b_o,\nonumber\\
 \Gamma_{oi,pj}&=\Cov(W_{oi},W_{pj}),\nonumber\\
 \Xi_{oi,p}&=\Cov(W_{oi},b_p),\qquad
 B^b_{op}=\Cov(b_o,b_p),
 \label{eq:parameter-moments}
\end{align}
where $i,j\in\{1,\ldots,d\}$ and $o,p\in\{1,\ldots,r\}$. A layer
subscript on these quantities specifies the parameter block used. The matrix
$B^b$ is the bias covariance; the scalar $B_k$ introduced below is an
accumulated Wasserstein error bound.

\subsection{Wasserstein Distance and Gaussian Covariance Transport}
For laws $P,Q$ with finite second moments, define
\begin{equation}
 \W^2(P,Q)=\inf_{\pi\in\Pi(P,Q)}\E_\pi\|U-V\|^2,
 \label{eq:w2}
\end{equation}
where $\Pi(P,Q)$ is the set of couplings of $P,Q$.
For a symmetric positive semidefinite matrix $K$, $K^{1/2}$ denotes its
positive semidefinite square root, $K^\dagger$ its Moore--Penrose
pseudoinverse, and $K^{\dagger/2}=(K^\dagger)^{1/2}$.
The next result supplies the Gaussian transport used after the layer's
non-Gaussian residual has been isolated.

\begin{proposition}[Gaussian transport, including singular covariance]
\label{pre:gaussian}\label{app:gaussian-coupling}
For $K_0,K_1\succeq0$,
\begin{align}
 \W^2(\N(m_0,K_0),\N(m_1,K_1))
 &=\|m_0-m_1\|^2+\bures^2(K_0,K_1),\nonumber\\
 \bures^2(K_0,K_1)
 &:=\tr K_0+\tr K_1
 -2\tr[(K_0^{1/2}K_1K_0^{1/2})^{1/2}].
 \label{eq:bures}
\end{align}
An optimal coupling can be chosen jointly Gaussian. For equal means, it
can be attached to an existing $G_0\sim\N(\mu,K_0)$ in the form
$G_*=\mu+A_0(G_0-\mu)+\zeta$, with a Gaussian innovation $\zeta$
independent of any existing random vector paired with $G_0$.
\end{proposition}
\begin{proof}See Appendix~\ref{app:transport-proof}.\end{proof}

\section{Constructing One Gaussian Closure Step}\label{sec:closure}
The moment identities in this section are exact under the incoming Gaussian.
Their purpose is to define the approximation before bounding its error.

\begin{definition}[Full-covariance Gaussian moment closure]\label{proposal:gmc}
Start with the exact first-layer Gaussian $q_1=p_1$. At each subsequent
layer, draw $Z\sim q_k$ independently of the fresh parameters, form
$Y=W_k\sigma_k(Z)+b_k$, and set
\begin{equation}
 q_{k+1}:=\N(\E Y,\Cov(Y)).\label{eq:closure}
\end{equation}
Retain the full covariance, including correlations between neurons, spatial
locations, or inputs. This Gaussian moment-matching step is the approximation step;
the moments used to define it are those of the propagated assumed law.
\end{definition}

\subsection{Exact Initialization}
\begin{proposition}[First affine layer]\label{prop:initialization}
For deterministic $x$, the law of $Z_1=W_0x+b_0$ is Gaussian with
\begin{align}
 m_1&=M_0x+\beta_0,\nonumber\\
 (C_1)_{op}&=B^b_{0,op}+\sum_{i,j}x_ix_j\Gamma_{0,oi,pj}
       +\sum_i x_i\Xi_{0,oi,p}+\sum_j x_j\Xi_{0,pj,o}.
 \label{eq:initialization}
\end{align}
Thus $q_1=p_1$ and the initial error bound is $B_1=0$.
For independent parameter entries with variances $V_{0,oi}$ and $v_{0,o}$,
\begin{equation}
 C_1=\diag\{V_0(x\odot x)+v_0\}.
 \label{eq:initialization-independent}
\end{equation}
\end{proposition}
\begin{proof}
The output is affine in a Gaussian parameter vector. Expanding $\Cov((W_0-M_0)x+b_0-\beta_0)$ gives~\eqref{eq:initialization}; independent entries leave only~\eqref{eq:initialization-independent}.
\end{proof}

\subsection{Activation Moments}
Suppress the layer index and let $Z\sim\N(m,C)$, $A=\sigma(Z)$,
$u=\E A$, and $S=\Cov(A)$. Set $s_i=\sqrt{C_{ii}}$.
\begin{proposition}[Gaussian activation integrals]\label{prop:activation-integrals}
For $T\sim\N(0,1)$ and $s_i>0$,
\begin{align}
 u_i&=\E\sigma(m_i+s_iT),\qquad
 S_{ii}=\E\sigma(m_i+s_iT)^2-u_i^2,\nonumber\\
 d_i&=\E\sigma'(m_i+s_iT).
 \label{eq:general-activation-marginals}
\end{align}
For $s_is_j>0$, take standard Gaussian $(T_i,T_j)$ with correlation
$\rho_{ij}=C_{ij}/(s_is_j)$. Then
\begin{equation}
 S_{ij}=\E[\sigma(m_i+s_iT_i)\sigma(m_j+s_jT_j)]-u_iu_j.
 \label{eq:general-activation-pairs}
\end{equation}
At $\rho_{ij}=\pm1$, use $T_j=\pm T_i$. If $s_i=0$, then
$u_i=\sigma(m_i)$ and the corresponding covariance row and column vanish.
For identity activation, $u=m$ and $S=C$.
\end{proposition}
\begin{proof}
Standardizing the Gaussian marginals and pairs gives the integrals. Zero-variance coordinates are constant and hence have zero activated covariance.
\end{proof}

\begin{proposition}[ReLU moments and pair covariance]\label{prop:pair}
For $\sigma=\relu$ and $a_i=m_i/s_i$ with $s_i>0$,
\begin{align}
 u_i&=s_i\phi(a_i)+m_i\Phi(a_i),\label{eq:relu-mean}\\
 \E(Z_i)_+^2&=(m_i^2+s_i^2)\Phi(a_i)+m_is_i\phi(a_i),
 \label{eq:relu-second}\\
 S_{ij}&=s_is_j\int_0^{\rho_{ij}}\Phi_2(a_i,a_j;t)\,dt,
 \quad s_is_j>0,\quad |\rho_{ij}|<1.
 \label{eq:pair}
\end{align}
Here $\Phi_2(a,b;t)$ is the standard bivariate Gaussian CDF with correlation
$t$. Integrals are oriented for negative correlation and have continuous
limits at $\rho_{ij}=\pm1$. Also $S_{ii}=\E(Z_i)_+^2-u_i^2$.
\end{proposition}
\begin{proof}
Write $Z_i=m_i+s_iT$ and integrate over $T>-a_i$.
The identities $\int_c^\infty t\phi(t)\,dt=\phi(c)$ and
$\int_c^\infty t^2\phi(t)\,dt=c\phi(c)+1-\Phi(c)$ give the two marginal
formulas. For fixed Gaussian marginals, Price's identity gives
\[
 \frac{d}{dt}\E[(Z_i)_+(Z_j)_+]
 =s_is_j\Pr(Z_i>0,Z_j>0)=s_is_j\Phi_2(a_i,a_j;t).
\]
The ReLU version follows by smooth approximation in the generalized Price
identity~\citep{voigtlaender2021}. At $t=0$, the covariance is zero, so
integration proves~\eqref{eq:pair}. For the endpoints, represent
$T_j=tT_i+\sqrt{1-t^2}\,V$ with independent standard Gaussian $V$.
This converges in $L^2$ to $\pm T_i$; Lipschitz continuity of ReLU and
Cauchy--Schwarz give convergence of the pair moments.
\end{proof}
\begin{table}[!htbp]
\centering\small
\renewcommand{\arraystretch}{1.2}

\begin{tabularx}{\textwidth}{@{}P{0.47\textwidth}P{0.25\textwidth}Y@{}}
\toprule
Activation $\sigma(t)$ & $\ell_\sigma$ & $h_\sigma$\\
\midrule
Identity: $t$ & $1$ & $0$\\
ReLU: $t_+$ & $1$ & --\\
Leaky ReLU: $\alpha t+(1-\alpha)t_+$ & $1$ & --\\
Tanh: $\tanh t$ & $1$ & $4/(3\sqrt3)$\\
Sigmoid: $(1+e^{-t})^{-1}$ & $1/4$ & $1/(6\sqrt3)$\\
Softplus: $\tau^{-1}\log(1+e^{\tau t})$ & $1$ & $\tau/4$\\
Exact GELU: $t\Phi(t)$ & $\Phi(\sqrt2)+\sqrt2\phi(\sqrt2)$ & $\sqrt{2/\pi}$\\
\bottomrule
\end{tabularx}
\caption{Activation constants. The scalar Lipschitz constant is
$\ell_\sigma=\operatorname*{ess\,sup}_{t\in\R}|\sigma'(t)|$ using the weak derivative. For twice differentiable activations,
$h_\sigma=\sup_t|\sigma''(t)|$ is a curvature bound. Here $\tau>0$ and
$0\leq\alpha\leq1$. The exact GELU is $t\Phi(t)$~\citep{hendrycks2016gelu}.}\label{tab:activation-constants}
\end{table}
\FloatBarrier
\subsection{Exact Random Affine Moments}
Let $A$ have mean $u$ and covariance $S$, independently of $(W,b)$.
Using the parameter moments in~\eqref{eq:parameter-moments}, the next
output is $Y=WA+b\in\R^r$.
\begin{proposition}[Affine propagation]\label{prop:affine}
The output moments satisfy
\begin{align}
 \E Y&=Mu+\beta,\nonumber\\
 \Cov(Y)_{op}&=(MSM^\top)_{op}+B^b_{op}
 +\sum_{i,j}\Gamma_{oi,pj}(S_{ij}+u_iu_j)\nonumber\\
 &\quad+\sum_i u_i\Xi_{oi,p}+\sum_j u_j\Xi_{pj,o}.
 \label{eq:affine-full}
\end{align}
If all parameter entries are independent, with weight variances $V_{oi}$ and
bias variances $v_o$, this becomes
\begin{equation}
 \Cov(Y)=MSM^\top+\diag\{V(\diag S+u\odot u)+v\}.
 \label{eq:affine-diagonal}
\end{equation}
Here $\diag S$ denotes the vector of diagonal entries; $\diag\{\cdot\}$
maps a vector to a diagonal matrix.
\end{proposition}
\begin{proof}
Conditional on $A=a$, the output has mean $Ma+\beta$ and covariance
\[
 \Cov(Y_o,Y_p\mid A=a)
 =\sum_{i,j}\Gamma_{oi,pj}a_ia_j+B^b_{op}
  +\sum_i a_i\Xi_{oi,p}+\sum_j a_j\Xi_{pj,o}.
\]
Total covariance adds $MSM^\top$ to the expectation of this expression.
Substituting $\E A_i=u_i$ and $\E A_iA_j=S_{ij}+u_iu_j$
gives~\eqref{eq:affine-full}. For independent entries, only
$\Gamma_{oi,oi}=V_{oi}$ and $B^b_{oo}=v_o$ remain, giving
\eqref{eq:affine-diagonal}.
\end{proof}
The uncertain-weight contribution uses the activation second moment
$S_{ii}+u_i^2$. Even with independent parameter entries, $MSM^\top$
generally gives a dense covariance between output neurons.

For the error analysis it is useful to separate the two parameter
contractions. Define $\delta W=W-M$, $\delta b=b-\beta$, and
\begin{align}
 \mathcal V(S)_{op}
 &:=\E[\delta W S\delta W^\top]_{op}
   =\sum_{i,j}\Gamma_{oi,pj}S_{ij},\nonumber\\
 \mathcal J(u)_{op}
 &:=\Cov(\delta W u+\delta b)_{op}\nonumber\\
 &=\sum_{i,j}\Gamma_{oi,pj}u_iu_j+B^b_{op}
   +\sum_i u_i\Xi_{oi,p}+\sum_j u_j\Xi_{pj,o}.
 \label{eq:affine-contractions}
\end{align}
Then $\Cov(Y)=MSM^\top+\mathcal V(S)+\mathcal J(u)$.
For independent entries, $\mathcal V(S)=\diag\{V\diag S\}$ and
$\mathcal J(u)=\diag\{V(u\odot u)+v\}$.

\section{Local Wasserstein Error: the Proof in Four Steps}\label{sec:theory}
The local bound follows from an activation projection, a Gaussian auxiliary vector, and a coupling whose cross term vanishes by orthogonality.

\subsection{Step 1: Project the Activation onto Its Gaussian Input}

The activation projection is taken in $L^2(\Omega;\R^d)$ onto affine functions of $Z$.

Let $Z\sim\N(m,C)$, $A=\sigma(Z)$, $u=\E A$, and $S=\Cov(A)$. Define
\begin{equation}\label{th:eq:D}
 D=\diag(d_i),\qquad
 d_i=\begin{cases}
 \E[\sigma'(Z_i)],&C_{ii}>0,\\
 0,&C_{ii}=0.
 \end{cases}
\end{equation}
The weak derivative exists almost everywhere for a Lipschitz activation.
For ReLU and $C_{ii}>0$, $d_i=\Phi(m_i/\sqrt{C_{ii}})$; for identity
at a nondegenerate coordinate, $d_i=1$. At a deterministic coordinate, any finite derivative convention gives
the same covariance and predictor because its covariance row is zero.
This is the centered Stein--Bussgang projection~\citep{demir2021bussgang}.

\begin{lemma}[Orthogonal projection of a Gaussian activation]\label{th:stein}
For every globally Lipschitz coordinatewise activation with $D$ defined in~\eqref{th:eq:D},
\begin{equation}\label{th:eq:stein}
 \Cov(A,Z)=DC,\qquad
 r=A-u-D(Z-m),\qquad R_A:=\Cov(r)=S-DCD\succeq0.
\end{equation}
Moreover, $\E r=0$ and $\Cov(r,Z)=0$, including when $C$ is singular.
\end{lemma}
\begin{proof}
Write $Z=m+F\xi$ with $FF^\top=C$ and standard Gaussian $\xi$. A zero-variance coordinate is constant. Otherwise Gaussian integration by parts gives $\E[(A_i-u_i)\xi_j]=F_{ij}\E\sigma'(Z_i)$. For Lipschitz $\sigma$, this follows by mollification and dominated convergence: derivatives remain bounded and converge almost everywhere under each nondegenerate Gaussian marginal. Multiplication by $F_{\ell j}$ and summation yield $\Cov(A_i,Z_\ell)=d_iC_{i\ell}$. Consequently $\Cov(r,Z)=0$, and covariance expansion gives $\Cov(r)=S-DCD\succeq0$. The argument uses no inverse of $C$.
\end{proof}

Orthogonality also gives the least-squares identity
\begin{equation}\label{th:eq:projection-minimum}
 \E\|A-u-F(Z-m)\|^2
 =\tr R_A+\tr\{(D-F)C(D-F)^\top\}.
\end{equation}
For singular $C$, coefficients on its null space need not be unique, but the predictor is well defined.

\subsection{Step 2: Construct an Auxiliary Gaussian Vector}
The activation projection alone does not describe a stochastic layer:
uncertain weights also multiply centered activations. The next result
separates both contributions from an auxiliary Gaussian vector.

\begin{proposition}[Auxiliary Gaussian vector and orthogonal layer residual]
\label{th:anchor}
Let $(\operatorname{vec}W,b)$ be jointly Gaussian and independent of
$Z\sim\N(m,C)$. Set $M=\E W$, $\beta=\E b$, $\delta W=W-M$,
and $\delta b=b-\beta$. With the activation moments and residual above,
\begin{align}
 G_0&=Mu+\beta+MD(Z-m)+\delta Wu+\delta b,\label{th:eq:anchor}\\
 e&=Mr+\delta W(A-u),\label{th:eq:output-decomposition}\\
 K_0&=MDCDM^\top+\mathcal J(u),\label{th:eq:K}\\
 R&=MR_AM^\top+\mathcal V(S).\label{th:eq:R}
\end{align}
Then $Y=WA+b=G_0+e$, the vector $G_0$ is Gaussian with mean $Mu+\beta$
and covariance $K_0$, and $\E e=0$, $\Cov(e,G_0)=0$, $\Cov(e)=R$.
In particular, $\Cov(Y)=K_0+R$.
\end{proposition}
\begin{proof}
Set $X=Z-m$, $a=A-u=DX+r$, and $p=\delta Wu+\delta b$. Then $Y=Mu+\beta+MDX+p+Mr+\delta Wa$. Since $X,p$ are independent Gaussians, $G_0$ is Gaussian with covariance $K_0$. Centering and parameter/input independence eliminate the cross term in $\Cov(e)$, giving $MR_AM^\top+\mathcal V(S)$. In $\Cov(e,G_0)$, the $Mr$--$MDX$ pairing vanishes by projection orthogonality, $Mr$--$p$ by independence, and $\delta Wa$--$MDX$ by $\E\delta W=0$. Conditioning on parameters and using $\E a=0$ removes $\delta Wa$--$p$, even with weight--bias correlation. Thus $e$ is centered and uncorrelated with $G_0$, proving all identities.
\end{proof}
The term $MR_AM^\top$ records activation nonlinearity, while
$\mathcal V(S)$ records random-weight interaction. Gaussian bias noise and
parameter noise evaluated at $u$ belong to the Gaussian component.
\subsection{Step 3: Couple the Auxiliary Vector to the Moment-matched Gaussian}
\begin{lemma}[Orthogonal Gaussian coupling]\label{th:coupling}
Suppose $Y=G_0+e$, where $G_0$ is Gaussian, $\E e=0$,
$\E\|e\|^2<\infty$, and $\Cov(e,G_0)=0$.
Let $K_0=\Cov(G_0)$ and $R=\Cov(e)$. Then
\begin{equation}\label{th:eq:generic}
 \W^2\!\left(\Law(Y),\N(\E Y,K_0+R)\right)
 \leq\tr R+\bures^2(K_0,K_0+R)\leq2\tr R.
\end{equation}
\end{lemma}
\begin{proof}
Put $\mu=\E G_0=\E Y$. Proposition~\ref{pre:gaussian} couples $G_0$ optimally to $G_*\sim\N(\mu,K_0+R)$ as
\[
 G_*=\mu+A_0(G_0-\mu)+\zeta,
\]
where $\zeta$ is Gaussian and independent of $(G_0,e)$, including for singular $K_0$. Thus $\E\|G_0-G_*\|^2=\bures^2(K_0,K_0+R)$, and orthogonality gives $\E[e^\top(G_0-G_*)]=0$. Consequently
\begin{equation}\label{th:eq:refined-coupling}
 \E\|Y-G_*\|^2=\tr R+\bures^2(K_0,K_0+R).
\end{equation}
For $\xi_R\sim\N(0,R)$ independent of $(G_0,e)$, the pair $(G_0,G_0+\xi_R)$ is an admissible Gaussian coupling, so
\begin{equation}\label{th:eq:bures-residual}
 0\leq\bures^2(K_0,K_0+R)\leq\tr R.
\end{equation}
The Wasserstein infimum and these two displays prove the result. The direct completion coupling also has cost $\E\|e-\xi_R\|^2=2\tr R$.
\end{proof}

\subsection{Step 4: Obtain the Local Closure Theorem}
The preceding results now apply to the actual random affine layer. The
Gaussian moment target is supplied by the exact covariance identity;
orthogonality makes the two squared transport costs additive.

\begin{theorem}[Local GMC bound]\label{th:local}
Under Proposition~\ref{th:anchor}, let $Q=\N(Mu+\beta,K_0+R)$ be the
moment-matched Gaussian of $Y=W\sigma(Z)+b$. Then
\begin{equation}
 \W(\Law(Y),Q)\leq
 \eta_{\rm ref}:=\sqrt{\tr R+\bures^2(K_0,K_0+R)}
 \leq\eta_{\rm basic}:=\sqrt{2\tr R}.
 \label{th:eq:local}
\end{equation}
This includes every globally Lipschitz coordinatewise activation, arbitrary
within-layer Gaussian parameter correlations, and singular covariance.
\end{theorem}
\begin{proof}
Proposition~\ref{th:anchor} gives $Y=G_0+e$ with $G_0$ Gaussian,
$\E e=0$, $\Cov(e,G_0)=0$, and residual covariance $R$.
Lemma~\ref{th:coupling} therefore applies to its moment-matched Gaussian $Q$.
\end{proof}

For independent parameter entries with weight variances $V_{oi}$ and bias
variances $v_o$, the same quantities reduce to
\begin{align}
 K_0&=MDCDM^\top+\diag\{V(u\odot u)+v\},\label{th:eq:Kdiag}\\
 R&=M(S-DCD)M^\top+\diag\{V\diag S\}.\label{th:eq:Rdiag}
\end{align}
Both allowances concern the same Gaussian; refinement replaces independent covariance completion by optimal Gaussian transport.

\begin{proposition}[Ordering and strict improvement of the local bounds]
\label{th:strict-improvement}
Let $K_0,R\succeq0$, and define
\begin{equation}
 \Delta(K_0,R):=
 \tr\bigl[(K_0^2+K_0^{1/2}RK_0^{1/2})^{1/2}\bigr]-\tr K_0.
 \label{th:eq:transport-gain}
\end{equation}
Then
\begin{align}
 0&\leq\Delta(K_0,R)\leq\tfrac12\tr R,\nonumber\\
 \eta_{\rm basic}^2-\eta_{\rm ref}^2
 &=\tr R-\bures^2(K_0,K_0+R)
 =2\Delta(K_0,R).\label{th:eq:bound-gap}
\end{align}
In particular, $\eta_{\rm ref}\leq\eta_{\rm basic}$, with strict inequality
if and only if $\tr(K_0R)>0$. Equality holds if and only if $K_0R=0$.
For $R\ne0$ and $K_0\succ0$, the improvement is strict.
\end{proposition}
\begin{proof}
Set $T=K_0^{1/2}RK_0^{1/2}\succeq0$. The covariance formula gives $\bures^2(K_0,K_0+R)=\tr R-2\Delta(K_0,R)$, and~\eqref{th:eq:bures-residual} bounds $\Delta$. By eigenvalue monotonicity, $\tr[(K_0^2+T)^{1/2}]>\tr K_0$ exactly when $T\ne0$: a nonzero positive semidefinite perturbation increases at least one eigenvalue. Finally $\tr T=\tr(K_0R)=\|R^{1/2}K_0^{1/2}\|_{\rm F}^2$, so $T=0$ is equivalent to $K_0R=0$.
\end{proof}

Strict improvement is therefore not automatic for singular covariance.
For example, $K_0=\diag(k,0)$ and $R=\diag(0,r)$ with $k,r>0$ have
$\bures^2(K_0,K_0+R)=r$, so both bounds are $\sqrt{2r}$.
For the scalar case $K_0=k\geq0$ and $R=r>0$,
\begin{equation}
 \eta_{\rm basic}^2=2r,\qquad
 \eta_{\rm ref}^2=r+(\sqrt{k+r}-\sqrt k)^2.
 \label{th:eq:scalar-bound-comparison}
\end{equation}
They agree at $k=0$ and satisfy $\eta_{\rm ref}<\eta_{\rm basic}$ for $k>0$.
\subsection{What Controls the Local Error Bound}
\begin{corollary}[Sensitivity of the local bound]\label{th:sensitivity}
Let $\Omega=\E[\delta W^\top\delta W]$. Then
\begin{equation}\label{th:eq:sensitivity}
 \eta_{\rm ref}^2\leq\eta_{\rm basic}^2
 \leq2\left\{\|M\|_{\mathrm{op}}^2\tr R_A
       +\lambda_{\max}(\Omega)\tr S\right\}.
\end{equation}
For independent weight entries,
$\lambda_{\max}(\Omega)=\max_i\sum_oV_{oi}$.
\end{corollary}
\begin{proof}
Apply $\tr(AB)\leq\lambda_{\max}(A)\tr B$ for positive semidefinite matrices
to $\tr R=\tr(M^\top M R_A)+\tr(\Omega S)$.
Independent entries make $\Omega=\diag\{\sum_oV_{oi}\}$.

\end{proof}

Small activation residuals and weak weight--activation interaction suffice
for small local error. Gaussian bias uncertainty belongs to the Gaussian component.
Deterministic identity layers have $R=0$, whereas random weights can create
non-Gaussianity even with identity activation: independent standard normals
$W,Z$ give $\E(WZ)^4=9$, rather than the Gaussian value three.

\section{Propagation through Depth and Numerical Moment Errors}\label{sec:depth}
We next combine the local estimate with stability of the stochastic layer and account for discrepancies in numerical moments.

\subsection{Propagating the Incoming Law}
\begin{lemma}[Propagation under independent layer parameters]\label{lem:propagation}
Let $T_k$ map an input law to the law of $W_k\sigma_k(Z)+b_k$, independently
of the layer parameters. With
\begin{equation}
 H_k=\E[W_k^\top W_k],\qquad
 L_k=\ell_k\sqrt{\lambda_{\max}(H_k)},
 \label{eq:layerfactor}
\end{equation}
one has $\W(T_kP,T_kQ)\le L_k\W(P,Q)$.
\end{lemma}
\begin{proof}
Choose any coupling $(U,V)$ of $P,Q$, independently of a shared draw of
$(W_k,b_k)$, and set $\Delta=\sigma_k(U)-\sigma_k(V)$. The shared biases
cancel. Conditioning first on the input pair gives
\[
 \E\|W_k\Delta\|^2
 =\E[\Delta^\top H_k\Delta]
 \le \lambda_{\max}(H_k)\E\|\Delta\|^2
 \le \ell_k^2\lambda_{\max}(H_k)\E\|U-V\|^2
 =L_k^2\E\|U-V\|^2.
\]
The last inequality uses the $\ell_k$-Lipschitz activation. Infimizing over couplings
and taking square roots proves the claim.
\end{proof}
The matrix in~\eqref{eq:layerfactor} can be formed directly from the parameter
moments:
\begin{equation}
 (H_k)_{ij}=(M_k^\top M_k)_{ij}
             +\sum_o\Gamma_{k,oi,oj}.
 \label{eq:layerfactor-entries}
\end{equation}
For independent weight entries, its second term is diagonal with diagonal
entry $\sum_o\Var(W_{k,oi})$.

\subsection{Accumulating Local Errors}
\begin{theorem}[Finite-network error]\label{th:global}
Initialize GMC with the exact first affine Gaussian $q_1=p_1$. At each later
layer, evaluate either local error bound in~\eqref{th:eq:local} under $q_k$.
With the propagation factor $L_k$ from Lemma~\ref{lem:propagation}, set
\begin{equation}\label{th:eq:recurrence}
 B_1=0,\qquad B_{k+1}=L_kB_k+\eta_k.
\end{equation}
Then $\W(p_k,q_k)\leq B_k$. Equivalently,
\begin{equation}\label{th:eq:unrolled}
 B_{K+1}=\sum_{k=1}^{K}\eta_k\prod_{j=k+1}^{K}L_j.
\end{equation}
\end{theorem}
\begin{proof}
Insert the propagated assumed law $T_kq_k$ in the triangle inequality and apply Lemma~\ref{lem:propagation} and Theorem~\ref{th:local}:
\[
 \W(p_{k+1},q_{k+1})
 \leq\W(T_kp_k,T_kq_k)+\W(T_kq_k,q_{k+1})
 \leq L_k\W(p_k,q_k)+\eta_k.
\]
Induction from $p_1=q_1$ and expansion of the recurrence prove the claim, with empty products equal to one. The exact incoming law need not be Gaussian.
\end{proof}

Only subsequent layers amplify a local error. When $K=0$, the initial Gaussian is exact.

\begin{corollary}[Range of the Bures improvement]\label{th:ratio}
On the same exact-moment GMC trajectory, let $B_{K+1,\rm basic}$ and
$B_{K+1,\rm ref}$ be obtained from the same propagation factors using,
respectively, $\eta_{k,\rm basic}$ and $\eta_{k,\rm ref}$. Then
\begin{equation}\label{th:eq:ratio}
 \frac{\eta_{\rm basic}}{\sqrt2}\leq\eta_{\rm ref}\leq\eta_{\rm basic},
 \qquad
 \frac{B_{K+1,\rm basic}}{\sqrt2}\leq B_{K+1,\rm ref}\leq B_{K+1,\rm basic}.
\end{equation}
For $B_{K+1,\rm basic}>0$, the fractional reduction is at most
$1-1/\sqrt2\simeq29.29\%$.
\end{corollary}
\begin{proof}
By~\eqref{th:eq:bures-residual}, $0\leq\bures^2(K_0,K_0+R)\leq\tr R$, which gives the local ratios. Nonnegative weighted sums in~\eqref{th:eq:unrolled} give the network ratios and
\begin{equation}\label{th:eq:global-bound-gap}
 B_{K+1,\rm basic}-B_{K+1,\rm ref}
 =\sum_k(\eta_{k,\rm basic}-\eta_{k,\rm ref})\prod_{j>k}L_j\geq0.
\end{equation}
Strict improvement occurs exactly when one layer has $\tr(K_{0,k}R_k)>0$ and a positive subsequent propagation product.
\end{proof}

For scalar $K_0=k$ and $R=r>0$, $\bures^2(k,k+r)=r^2/(\sqrt{k+r}+\sqrt k)^2$. Hence the lower ratio $1/\sqrt2$ is approached as $k/r\to\infty$, but is not attained for nonzero $R$.

\subsection{Numerical Moment Discrepancies}\label{sec:numericalbound}
The ideal recurrence separates distributional closure from the numerical
calculation of moments. To preserve this separation, define the numerical
error at the current incoming numerical Gaussian, not at a different ideal
trajectory.

Let $\widehat q_k$ be the Gaussian supplied to a numerical step, and let
$q^*_{k+1}$ be the exact moment-matched Gaussian of $T_k\widehat q_k$. If the
exact and returned Gaussian moments are $(m^*,C^*)$ and
$(\widehat m,\widehat C)$, respectively, put
\begin{equation}
 \varepsilon_k^2:=\W^2(q^*_{k+1},\widehat q_{k+1})
 =\|m^*-\widehat m\|^2+\bures^2(C^*,\widehat C).
 \label{th:eq:numerical}
\end{equation}
\begin{proposition}[Propagation with numerical moment discrepancies]
\label{th:numerical}
Let $\eta_k$ be an exact local Wasserstein error bound evaluated under
$\widehat q_k$. Then
\begin{equation}
 \W(p_{k+1},\widehat q_{k+1})
 \leq L_k\W(p_k,\widehat q_k)+\eta_k+\varepsilon_k.
 \label{th:eq:numrecurrence}
\end{equation}
Starting with $\widehat B_1\geq\W(p_1,\widehat q_1)$, the recursion
$\widehat B_{k+1}=L_k\widehat B_k+\eta_k+\varepsilon_k$ gives
\begin{equation}
 \widehat B_{K+1}=\widehat B_1\prod_{j=1}^KL_j
 +\sum_{k=1}^K(\eta_k+\varepsilon_k)\prod_{j=k+1}^KL_j,
 \label{th:eq:numunrolled}
\end{equation}
and $\W(p_{K+1},\widehat q_{K+1})\leq\widehat B_{K+1}$.
\end{proposition}
\begin{proof}
Insert the three comparisons
$T_kp_k\to T_k\widehat q_k\to q^*_{k+1}\to\widehat q_{k+1}$
into the triangle inequality. Lemma~\ref{lem:propagation} bounds the first
term by $L_k\W(p_k,\widehat q_k)$; Theorem~\ref{th:local} bounds the
second by $\eta_k$; Proposition~\ref{pre:gaussian} evaluates the third
as~\eqref{th:eq:numerical}. Induction and expansion give the stated sum.
\end{proof}
For a numerically validated calculation, upper bounds on $\eta_k$ and
$\varepsilon_k$ replace their exact values in the same recurrence.

\section{The GMC Algorithm}\label{sec:algorithm}
The exact-moment algorithm consists of the following updates, with parameter contractions defined in~\eqref{eq:affine-contractions}.
\begin{enumerate}
\item Initialize $m_1=M_0x+\beta_0$, $C_1=\mathcal J_0(x)$, and $B_1=0$; precompute $L_k$ from~\eqref{eq:layerfactor}.
\item At each $k=1,\ldots,K$, compute $u_k,S_k,D_k$ under $\N(m_k,C_k)$ using the activation integrals and~\eqref{th:eq:D}.
\item Form $R_{A,k}=S_k-D_kC_kD_k$, and
\[
 K_{0,k}=M_kD_kC_kD_kM_k^\top+\mathcal J_k(u_k),\qquad
 R_k=M_kR_{A,k}M_k^\top+\mathcal V_k(S_k).
\]
\item Return the next moments $m_{k+1}=M_ku_k+\beta_k$, $C_{k+1}=K_{0,k}+R_k$, and update $B_{k+1}=L_kB_k+\eta_k$ with~\eqref{th:eq:local}.
\end{enumerate}
The output is $q_{K+1}=\N(m_{K+1},C_{K+1})$ with $\W(p_{K+1},q_{K+1})\leq B_{K+1}$. Retain the incoming moments until both covariances are formed. The basic allowance returns the same Gaussian; identity layers may use Corollary~\ref{cor:combined-allowance}. Numerical updates use the current numerical Gaussian and add a valid discrepancy allowance as in~\eqref{th:eq:numrecurrence}.

\section{Activation Residuals and Small-noise Accuracy}\label{sec:useful-bounds}
The sensitivity estimate in Corollary~\ref{th:sensitivity} reduces the
local problem to $\tr R_A$, $\tr S$, and weight uncertainty. We now bound
these terms using the activation's structure.

\subsection{Leaky ReLU and Bounded Activation Curvature}
For leaky ReLU $\sigma_\alpha(z)=\alpha z+(1-\alpha)z_+$, $0\leq\alpha\leq1$, linearity of projection gives
\begin{equation}\label{act:eq:leaky-residual}
 R_{A,\alpha}=(1-\alpha)^2R_{A,+}.
\end{equation}
The activation moments follow from~\eqref{eq:general-activation-marginals}--\eqref{eq:general-activation-pairs}; the random-weight interaction uses their full covariance.

\begin{proposition}[Smooth-activation residual]\label{act:curvature}
Let $\sigma\in C^2(\R)$ satisfy $|\sigma'|\leq\ell_\sigma$ and
$|\sigma''|\leq h_\sigma$. For $Z\sim\N(m,C)$, the activation projection
residual satisfies
\begin{equation}
 \tr R_A\leq\frac12\sum_i C_{ii}^2\E[\sigma''(Z_i)^2]
       \leq\frac{h_\sigma^2}{2}\sum_i C_{ii}^2,
 \qquad \tr S\leq\ell_\sigma^2\tr C.
 \label{act:eq:curvature-residual}
\end{equation}
Consequently, with $\Omega=\E[\delta W^\top\delta W]$,
\begin{equation}
 \eta_{\rm ref}^2\leq\eta_{\rm basic}^2
 \leq\|M\|_{\rm op}^2h_\sigma^2\sum_i C_{ii}^2
      +2\ell_\sigma^2\lambda_{\max}(\Omega)\tr C.
 \label{act:eq:curvature-allowance}
\end{equation}
The statements allow arbitrary input correlations and singular covariance.
\end{proposition}
\begin{proof}
For $s_i^2=C_{ii}>0$, expand $g_i(t)=\sigma(m_i+s_it)=\sum_{n\geq0}a_{i,n}\psi_n(t)$ in orthonormal Gaussian Hermite polynomials. Integration by parts gives $a_{i,0}=u_i$, $a_{i,1}=s_id_i$, so
\[
 (R_A)_{ii}=\sum_{n\geq2}a_{i,n}^2
 \leq\tfrac12\sum_{n\geq2}n(n-1)a_{i,n}^2
 =\tfrac12s_i^4\E[\sigma''(Z_i)^2].
\]
The Sobolev identity follows from $\psi_n'=\sqrt n\,\psi_{n-1}$; bounded derivatives and linear growth ensure integrability. Constant coordinates contribute zero. Sum over $i$, bound $|\sigma''|$ by $h_\sigma$, and use an independent copy $Z'$ to obtain $\tr S=\tfrac12\E\|\sigma(Z)-\sigma(Z')\|^2\leq\ell_\sigma^2\tr C$. Corollary~\ref{th:sensitivity} gives the allowance.
\end{proof}

The constants in Table~\ref{tab:activation-constants} make this bound explicit
for tanh, sigmoid, softplus with fixed $\tau$, and exact GELU. For a
convolution, substitute
$\Omega=\sum_{a,b}(\Sigma_\theta)_{ab}T_a^\top T_b$.
If $\tr C=O(\epsilon^2)$ and $\lambda_{\max}(\Omega)=O(\epsilon^2)$,
with bounded $M$ and fixed activation constants, both terms in
\eqref{act:eq:curvature-allowance} are $O(\epsilon^4)$ and
$\eta_{\rm ref},\eta_{\rm basic}=O(\epsilon^2)$.
\subsection{Standardized Distances from ReLU Thresholds}
Consider the Gaussian input $Z\sim\N(m,C)$ to one closure step, and write
$s_i=\sqrt{C_{ii}}$. For $s_i>0$, define the standardized distance from the ReLU threshold
$t_i=|m_i|/s_i$. A large $t_i$ means that coordinate $i$ rarely crosses its
ReLU threshold. Let $\phi$ and $\Phi$ be the standard Gaussian density and
distribution function, and, for $t\geq0$, define
\begin{align}
 q(t)&=\Phi(-t),\qquad h(t)=\phi(t)-tq(t),\nonumber\\
 g_2(t)&=(1+t^2)q(t)-t\phi(t),\nonumber\\
 \kappa(t)&=g_2(t)-h(t)^2-q(t)^2.\label{use:eq:kappa}
\end{align}
Here $q(t)$ is the probability of crossing the threshold, $h(t)$ is the
mean positive excursion of a standard Gaussian beyond $t$, and $g_2(t)$
is its second moment. The function $\kappa$ measures the part of a rectified
Gaussian that remains after its best affine prediction.

\begin{proposition}[ReLU residual variance]\label{use:margin}
For the ReLU residual covariance $R_A=S-DCD$ in Lemma~\ref{th:stein},
\begin{equation}
 \tr R_A=\sum_{i:s_i>0}s_i^2\kappa(t_i),\qquad
 0\leq\kappa(t)\leq g_2(t)\leq\tfrac12e^{-t^2/2}.
 \label{use:eq:gate-residual}
\end{equation}
Coordinates with $s_i=0$ contribute zero. These identities and inequalities
hold for arbitrary correlations and singular $C$. Consequently, with
$\Omega=\E[(W-M)^\top(W-M)]$, either local error bound satisfies
\begin{equation}
 \eta_{\rm ref}^2\leq\eta_{\rm basic}^2
 \leq\|M\|_{\rm op}^2
        \sum_{i:s_i>0}s_i^2e^{-t_i^2/2}
       +2\lambda_{\max}(\Omega)\tr C.
 \label{use:eq:margin-allowance}
\end{equation}
\end{proposition}
\begin{proof}
For $Z=m+sT$, $a=m/s$, the marginal formulas give the residual variance divided by $s^2$ as
\begin{equation}\label{use:eq:scalar-residual-proof}
 (1+a^2)\Phi(a)+a\phi(a)-\{\phi(a)+a\Phi(a)\}^2-\Phi(a)^2.
\end{equation}
Subtracting a linear function does not change the orthogonal residual. Since $(-Z)_+=Z_+-Z$, reflection shows that this variance depends only on $|a|$. At $a=-t$ it is $\kappa(t)$, which is nonnegative and at most $g_2(t)$. Moreover
\[
 g_2(t)=\E(T-t)_+^2
 =e^{-t^2/2}\int_0^\infty u^2e^{-tu}\phi(u)\,du
 \leq\tfrac12e^{-t^2/2}.
\]
Taking diagonal entries and summing proves the trace bound; constant coordinates contribute zero, without restrictions on correlations. ReLU's 1-Lipschitz property gives $\tr S\leq\tr C$ by an independent-copy argument. Substitution into Corollary~\ref{th:sensitivity} proves~\eqref{use:eq:margin-allowance}.
\end{proof}

The exponential term isolates uncertainty about which side of a ReLU threshold
is active. Its value at the threshold is not zero:
$\kappa(0)=1/4-1/(2\pi)$. Moving a mean far from the threshold suppresses
this source of non-Gaussianity, but leaves the interaction between uncertain
weights and fluctuating inputs. The latter is the second term of
\eqref{use:eq:margin-allowance}. Correlation still affects the full matrix
$R_A$ and its propagation by $M$; the scalar envelope bounds its trace.

\subsection{Small Parameter Uncertainty and Depth}

Fix the input, the finite widths, the depth, and the parameter means. Scale
the centered parameter uncertainty by one number $\epsilon>0$:
\begin{equation}
 W_k^{(\epsilon)}=M_k+\epsilon U_k,\qquad
 b_k^{(\epsilon)}=\beta_k+\epsilon v_k,\quad k=0,\ldots,K.
 \label{use:eq:noise-family}
\end{equation}
The centered Gaussian vectors $(\operatorname{vec}U_k,v_k)$ have fixed
covariances and are independent across layers; correlations within a layer
are allowed. Define the deterministic preactivations of the deterministic network formed from parameter means by
\begin{equation}
 \bar z_1=M_0x+\beta_0,\qquad
 \bar z_{k+1}=M_k\sigma_k(\bar z_k)+\beta_k.
 \label{use:eq:mean-network}
\end{equation}

\begin{lemma}[Gaussian moment control under parameter scaling]
\label{use:moment-control}
For the family~\eqref{use:eq:noise-family} at fixed architecture and globally
Lipschitz activations, the exact-moment GMC trajectory satisfies
\begin{equation}
 \tr C_k^{(\epsilon)}=O(\epsilon^2),\qquad
 m_k^{(\epsilon)}-\bar z_k=O(\epsilon),
 \label{use:eq:noise-moments}
\end{equation}
and its means are bounded as $\epsilon\downarrow0$.
\end{lemma}
\begin{proof}
Initially $m_1=\bar z_1$ and $C_1=\epsilon^2\Cov(U_0x+v_0)$. If the claims hold at layer $k$, Lipschitz continuity gives $\tr S\leq\ell_k^2\tr C=O(\epsilon^2)$ and
\[
 \|u-\sigma_k(\bar z_k)\|
 \leq\ell_k(\|m-\bar z_k\|+\sqrt{\tr C})=O(\epsilon).
\]
Thus $u$ is bounded and the next mean has the required error. Exact covariance propagation gives
\[
 C_{k+1}=M_kSM_k^\top+\epsilon^2\E[U_kSU_k^\top]
           +\epsilon^2\Cov(U_ku+v_k).
\]
The traces of these terms are respectively $O(\epsilon^2)$, $O(\epsilon^4)$ and $O(\epsilon^2)$, completing induction, also for shared-kernel matrices.
\end{proof}
This common estimate supplies the fluctuation scale for both the ReLU and
smooth-activation results below.
\begin{theorem}[Quadratic small-uncertainty bound for ReLU]
\label{use:small-noise}
Suppose every activation is ReLU or identity, and every coordinate to which
ReLU is applied in the deterministic network has $|\bar z_{k,i}|\geq\gamma$
for some $\gamma>0$. Identity layers
require no margin condition. Let $B_{K+1}^{(\epsilon)}$ be either the basic
or refined exact-moment error bound of Theorem~\ref{th:global}. There exist
finite constants $A,c,\epsilon_0>0$, depending on this fixed network but not
on $\epsilon$, such that
\begin{equation}
 \W(p_{K+1}^{(\epsilon)},q_{K+1}^{(\epsilon)})
 \leq B_{K+1}^{(\epsilon)}
 \leq A\epsilon^2+A\epsilon e^{-c/\epsilon^2},
 \qquad 0<\epsilon\leq\epsilon_0.
 \label{use:eq:small-noise}
\end{equation}
In particular, the error bound is $O(\epsilon^2)$. If $U_k=0$ for every
postinitial layer $k=1,\ldots,K$, the $A\epsilon^2$ term can be omitted,
even when the biases remain uncertain.
\end{theorem}
\begin{proof}
By Lemma~\ref{use:moment-control} and finiteness of the architecture, $\tr C_k\leq V\epsilon^2$ uniformly over layers for small enough $\epsilon$. The deterministic margin gives $|m_{k,i}|\geq\gamma/2$, hence $t_{k,i}^2\geq\gamma^2/(4V\epsilon^2)$ whenever that coordinate has positive variance. Proposition~\ref{use:margin} yields
\begin{equation}\label{use:eq:small-noise-residual}
 \tr R_{A,k}\leq\tfrac12V\epsilon^2
                 e^{-\gamma^2/(8V\epsilon^2)}.
\end{equation}
Identity layers have zero activation residual. Also $\Omega_k=\epsilon^2\E[U_k^\top U_k]$ and $\tr S_k\leq V\epsilon^2$. The sensitivity bound and $\sqrt{a+b}\leq\sqrt a+\sqrt b$ therefore give $\eta_k\leq A_k\epsilon e^{-c/\epsilon^2}+A_k\epsilon^2$, with the second summand absent when $U_k=0$. The factors $L_k^2=\lambda_{\max}(M_k^\top M_k+\epsilon^2\E U_k^\top U_k)$ are uniformly bounded. Substitution into the finite sum~\eqref{th:eq:unrolled} proves both assertions. If $K=0$, the Gaussian output is exact.
\end{proof}

If $\sqrt{\tr C_{K+1}^{(\epsilon)}}\geq c_0\epsilon$, the relative allowance is $O(\epsilon)$ as well. Constants need not be uniform in width or depth. The quadratic term combines $O(\epsilon^2)$ activation variance and weight variance.

The margin condition cannot be omitted. For the two-layer scalar example
$Z_1=\epsilon T$, $Z_2=(Z_1)_+$ with $T\sim\N(0,1)$,
Proposition~\ref{th:scalar} and scaling of $\W$ give
\begin{equation}
 \W(p_2,q_2)=B_{2,\rm ref}
 =\epsilon\sqrt{1-\frac1\pi-\sqrt{\frac12-\frac1{2\pi}}}
 \simeq0.31284\epsilon.
 \label{use:eq:boundary-rate}
\end{equation}
Thus a deterministic preactivation exactly at the ReLU threshold can retain a first-order
closure error, even with deterministic downstream weights.

\begin{corollary}[Quadratic small-uncertainty bound for smooth activations]
\label{act:smooth-network}
Consider the parameter family~\eqref{use:eq:noise-family} at fixed finite
architecture and deterministic input. Suppose every activation is identity
or is $C^2$ with bounded first and second derivatives. Convolutional layers
with fixed geometry and Gaussian shared kernels are included. There exist
$A,\epsilon_0>0$, independent of $\epsilon$, such that
\begin{equation}
 \W(p_{K+1}^{(\epsilon)},q_{K+1}^{(\epsilon)})
 \leq B_{K+1}^{(\epsilon)}\leq A\epsilon^2,
 \qquad 0<\epsilon\leq\epsilon_0,
 \label{act:eq:smooth-network}
\end{equation}
for either exact-moment error bound. No condition on the deterministic
preactivation values is required.
\end{corollary}
\begin{proof}
By Lemma~\ref{use:moment-control}, the Gaussian means are bounded and $\tr C_k^{(\epsilon)}=O(\epsilon^2)$. 
Now $\Omega_k^{(\epsilon)}=\epsilon^2\E[U_k^\top U_k]$,
$\sum_i(C_{k,ii}^{(\epsilon)})^2=O(\epsilon^4)$, and
\eqref{act:eq:curvature-allowance} gives
$\eta_k^{(\epsilon)}=O(\epsilon^2)$. Identity has zero activation
residual and satisfies the same estimate. The factors
\[
 L_k^{(\epsilon)}=\ell_k\sqrt{\lambda_{\max}
       (M_k^\top M_k+\epsilon^2\E[U_k^\top U_k])}
\]
are uniformly bounded near zero. The finite sum in
\eqref{th:eq:unrolled} therefore yields
$B_{K+1}^{(\epsilon)}\leq A\epsilon^2$. The initial law is exact, so
Theorem~\ref{th:global} proves the claimed network error bound.
\end{proof}
For smooth nonlinear activations, removing postinitial weight uncertainty need not remove the quadratic curvature term.

The depth dependence can also be read directly from the recurrence. If a
collection of closure steps obeys $L_k\leq\ell<1$ and $\eta_k\leq\bar\eta$,
then, starting with $B_1=0$,
\begin{equation}
 B_{K+1}\leq\bar\eta\frac{1-\ell^K}{1-\ell}
 \leq\frac{\bar\eta}{1-\ell}.\label{use:eq:contractive-depth}
\end{equation}
If $L_k\leq1$, the corresponding estimate is $B_{K+1}\leq K\bar\eta$.
These are sufficient conditions, obtained by summing the nonnegative terms
in~\eqref{th:eq:unrolled}; they assert no uniform control for an expanding
network. The factors $L_k$ are global and may overestimate propagation along
the particular incoming laws.

\section{Sharpness, Width Averaging, and Moment Matching}\label{sec:sharpness}
Scalar rectification tests the sharpness of the local coupling and separates moment preservation from minimum Gaussian Wasserstein error. A second scalar construction establishes the optimal small-noise exponent within the model class. A width-averaging family then demonstrates that small residual covariance is sufficient but not necessary for accurate GMC.

\subsection{Exact Scalar Rectification and Gaussian Approximation}

\begin{proposition}[Exact Wasserstein error of scalar rectification]\label{th:scalar}
Let $A=(m+sT)_+$ with $T\sim\N(0,1)$ and $s>0$. Set
$u=\E A$, $v=\Var(A)$, and $c=s\Phi(m/s)$. Then
\begin{equation}\label{th:eq:scalar}
 \W^2(\Law(A),\N(u,v))
 =2v-2c\sqrt v
 =(v-c^2)+(\sqrt v-c)^2.
\end{equation}
The refined bound in Theorem~\ref{th:local} is exact for this closure.
\end{proposition}
\begin{proof}
The common-normal coupling $(A,u+\sqrt vT)$ pairs equal quantiles and is
therefore optimal, including the atom at zero for $T\le-m/s$.
Gaussian integration by parts gives
$\E[(A-u)T]=s\Pr(T>-m/s)=c$. Its cost is
\[
 \E\{(A-u)-\sqrt vT\}^2=2v-2c\sqrt v.
\]
The auxiliary Gaussian $u+cT$ has $K_0=c^2$, while $R=v-c^2$ and
$\bures^2(c^2,v)=(\sqrt v-c)^2$ since $c\geq0$. Thus the refined
error bound equals this optimal cost.
\end{proof}

\begin{corollary}[Wasserstein-optimal scalar Gaussian]\label{th:best}
Under Proposition~\ref{th:scalar}, the Gaussian minimizing Wasserstein distance
to $\Law(A)$ is $\N(u,c^2)$, with minimum squared distance $v-c^2$. The
moment-matched Gaussian has excess squared distance $(\sqrt v-c)^2$.
\end{corollary}
\begin{proof}
For any $a\in\R$ and $t\geq0$, the monotone coupling with $a+tT$ gives
\[
 \W^2(\Law(A),\N(a,t^2))
 =(u-a)^2+v+t^2-2tc
 =(u-a)^2+(t-c)^2+v-c^2.
\]
The minimum is attained at $a=u$, $t=c$.
\end{proof}

The scalar Gaussian minimization is the $L^2(0,1)$ projection of the
quantile function onto the functions $a+t\Phi^{-1}$ with $t\geq0$~\citep{delbarrio1999}. For a rectified Gaussian, its explicit form
shows that moment preservation and minimum Gaussian Wasserstein error are
different objectives. For $m=0,s=1$, substitute
$u=1/\sqrt{2\pi}$, $v=1/2-1/(2\pi)$, and $c=1/2$ into
\eqref{th:eq:scalar} to obtain
\begin{equation}\label{th:eq:floor}
 \W^2(\Law(T_+),\N(u,v))
 =1-\frac1\pi-\sqrt{\frac12-\frac1{2\pi}},
 \qquad \W\simeq0.31284.
\end{equation}
The positive error in~\eqref{th:eq:floor} remains under arbitrarily accurate
moment integration. The moment-matched Gaussian is nondegenerate and assigns zero probability
to $\{0\}$, while $\Law(T_+)$ assigns probability $1/2$ to that set. For $s=0$, the activated law is deterministic and GMC is exact.

\subsection{Attained Quadratic Error from Random-weight Interaction}
\begin{proposition}[Quadratic small-noise sharpness]\label{prop:quadratic-sharpness}
Let $U,T,V$ be independent standard Gaussian variables and, for $\epsilon>0$, define
\[
 Y_\epsilon=(1+\epsilon U)(1+\epsilon T)+\epsilon V,
 \qquad Q_\epsilon=\N(1,3\epsilon^2+\epsilon^4).
\]
This is an admissible two-layer network with identity activation, and $Q_\epsilon$ is its GMC output. With $c_*=\tfrac43\phi(1)$,
\begin{equation}\label{eq:quadratic-sharpness}
 c_*\leq\liminf_{\epsilon\downarrow0}
 \frac{\W(\Law(Y_\epsilon),Q_\epsilon)}{\epsilon^2}
 \leq\limsup_{\epsilon\downarrow0}
 \frac{\W(\Law(Y_\epsilon),Q_\epsilon)}{\epsilon^2}
 \leq1.
\end{equation}
In particular, $\W(\Law(Y_\epsilon),Q_\epsilon)=\Theta(\epsilon^2)$.
\end{proposition}
\begin{proof}
The first affine layer is $Z_1=1+\epsilon T$; the second has $W_1=1+\epsilon U$, $b_1=\epsilon V$, independently. Put $\mathsf S=U+T+V$, $H=UT$. Then $Y_\epsilon=1+\epsilon\mathsf S+\epsilon^2H$, with $\mathsf S\sim\N(0,3)$, $\E H=\E\mathsf S H=0$, and $\E H^2=1$. Thus $Q_\epsilon$ has the stated moments, $G_{0,\epsilon}=1+\epsilon\mathsf S$, and $R_\epsilon=\epsilon^4$. Theorem~\ref{th:local} gives
\begin{equation}\label{eq:quadratic-sharpness-upper}
 \W^2(\Law(Y_\epsilon),Q_\epsilon)
 \leq\epsilon^4\left[1+
 \frac{\epsilon^2}{(\sqrt{3+\epsilon^2}+\sqrt3)^2}\right],
\end{equation}
which proves the upper limit.

For the lower limit use the odd 1-Lipschitz function $\psi(s)=s-2\max\{-\sqrt3,\min(s,\sqrt3)\}$ and $f_\epsilon(y)=\epsilon\psi((y-1)/\epsilon)$. Symmetry gives $\E_{Q_\epsilon}f_\epsilon=\E\psi(\mathsf S)=0$. The difference quotient $[\psi(\mathsf S+\epsilon H)-\psi(\mathsf S)]/\epsilon$ is bounded by $|H|$ and converges almost surely to $H\psi'(\mathsf S)$; the two breakpoints have probability zero. Dominated convergence gives
\begin{equation}\label{eq:quadratic-sharpness-observable}
 \lim_{\epsilon\downarrow0}\epsilon^{-2}\E f_\epsilon(Y_\epsilon)
 =\E[H\psi'(\mathsf S)].
\end{equation}
Gaussian conditioning gives $\E[UT\mid\mathsf S=s]=(s^2-3)/9$, while $\psi'(s)=\operatorname{sign}(s^2-3)$ almost everywhere. Hence, for standard Gaussian $G$,
\[
 \E[H\psi'(\mathsf S)]=\tfrac19\E|\mathsf S^2-3|
 =\tfrac13\E|G^2-1|=\tfrac43\phi(1).
\]
The last equality follows from centering $G^2-1$ and integrating its positive tail. For every coupling, Lipschitz continuity and Cauchy--Schwarz give $W_2\geq|\E f_\epsilon(Y_\epsilon)-\E_{Q_\epsilon}f_\epsilon|$. This proves the positive lower limit and the attained order.
\end{proof}

Here $c_*\simeq0.32263$. The result gives an attained order at one fixed architecture, without an exact asymptotic constant or uniformity over width and depth.

\begin{lemma}[Scalar moment Gaussians do not increase Wasserstein distance]\label{lem:scalar-moment-contraction}
For scalar laws $P,Q$ with finite second moments, write $\mathcal G(P)$ and $\mathcal G(Q)$ for their moment Gaussians, allowing zero variance. Then
\[
 \W(\mathcal G(P),\mathcal G(Q))\leq\W(P,Q).
\]
\end{lemma}
\begin{proof}
For any coupling $(X,Y)$, let $m_X,m_Y$ and $s_X,s_Y$ be the marginal means and standard deviations. Centering the difference and applying the reverse triangle inequality in $L^2$ give
\[
 \E|X-Y|^2=(m_X-m_Y)^2+
 \E|(X-m_X)-(Y-m_Y)|^2
 \geq(m_X-m_Y)^2+(s_X-s_Y)^2.
\]
The right side is the squared Gaussian distance by~\eqref{eq:bures}. Infimizing over couplings proves the claim.
\end{proof}

\begin{corollary}[Sharpness with a positive ReLU margin]\label{cor:relu-quadratic-sharpness}
With $U,T,V$ as in Proposition~\ref{prop:quadratic-sharpness}, set
\[
 \widetilde Y_\epsilon=(1+\epsilon U)(1+\epsilon T)_++\epsilon V,
 \qquad \widetilde Q_\epsilon=\mathcal G(\Law(\widetilde Y_\epsilon)).
\]
This is a two-layer ReLU network whose deterministic preactivation margin is one. Its GMC output is $\widetilde Q_\epsilon$, and~\eqref{eq:quadratic-sharpness} holds with $Y_\epsilon,Q_\epsilon$ replaced by $\widetilde Y_\epsilon,\widetilde Q_\epsilon$. In particular, its closure error is $\Theta(\epsilon^2)$.
\end{corollary}
\begin{proof}
Couple the two outputs through the same $U,T,V$, and use $z_-:=\max\{-z,0\}$. Independence and Proposition~\ref{use:margin} give
\begin{align}
 d_\epsilon^2
 &:=\E|\widetilde Y_\epsilon-Y_\epsilon|^2
 =(1+\epsilon^2)\E[(1+\epsilon T)_-^2]\nonumber\\
 &=(1+\epsilon^2)\epsilon^2g_2(1/\epsilon)
 \leq\tfrac12(1+\epsilon^2)\epsilon^2
           e^{-1/(2\epsilon^2)}.
 \label{eq:relu-identity-coupling}
\end{align}
Thus the output-law distance is at most $d_\epsilon$, and Lemma~\ref{lem:scalar-moment-contraction} gives $\W(\widetilde Q_\epsilon,Q_\epsilon)\leq d_\epsilon$. Two applications of the triangle inequality yield
\[
 \left|\W(\Law(\widetilde Y_\epsilon),\widetilde Q_\epsilon)
      -\W(\Law(Y_\epsilon),Q_\epsilon)\right|
 \leq2d_\epsilon=o(\epsilon^2).
\]
The first-layer input is exactly Gaussian, so its output moment Gaussian is also its one-step GMC law. The asserted limits follow from Proposition~\ref{prop:quadratic-sharpness}.
\end{proof}

\subsection{Averaging Can Produce Gaussian Outputs with a Large Residual}
\begin{proposition}[A width-averaging limitation of the residual allowance]\label{prop:width-averaging}
Let $Z,U\sim\N(0,I_n)$ be independent and define
\[
 Y_n=\frac1{\sqrt n}\sum_{i=1}^nU_iZ_i,
 \qquad Q_n=\N(0,1).
\]
This is an admissible identity-activation network with moment Gaussian $Q_n$. The basic and refined local allowances both equal $\sqrt2$ for every $n$, whereas
\begin{equation}\label{eq:width-averaging-bound}
 \W^2(\Law(Y_n),Q_n)
 \leq2\left[1-\sqrt{\frac2n}
          \frac{\Gamma((n+1)/2)}{\Gamma(n/2)}\right]
 \leq\frac2n.
\end{equation}
Here $\Gamma$ denotes the Euler gamma function. The actual approximation error therefore tends to zero while neither residual allowance decreases.
\end{proposition}
\begin{proof}
Generate $Z$ by a Gaussian bias layer, then use $W=n^{-1/2}U^\top$ with identity activation and zero bias. The output has mean zero and variance one. Here $u=0$, $S=I_n$, $R_A=0$, and $M=0$, so $K_0=0$, $R=1$ and both allowances equal $\sqrt2$.

Conditionally on $U$, the output is centered Gaussian with variance $V_n=n^{-1}\sum_iU_i^2$. Its law is therefore $\sqrt{V_n}G$ with independent standard Gaussian $G$. Coupling to $G$ gives
\[
 W_2^2\leq\E(\sqrt{V_n}-1)^2=2(1-\E\sqrt{V_n}).
\]
Since $nV_n\sim\chi_n^2$, its density gives $\E\sqrt{V_n}=\sqrt{2/n}\,\Gamma((n+1)/2)/\Gamma(n/2)$. Finally $(\sqrt v-1)^2\leq(v-1)^2$ for $v\geq0$ and $\Var(V_n)=2/n$, proving both inequalities.
\end{proof}

Stirling's formula gives
\[
 2\left[1-\sqrt{\frac2n}
          \frac{\Gamma((n+1)/2)}{\Gamma(n/2)}\right]
 =\frac1{2n}+O(n^{-2}).
\]
This is an asymptotic evaluation of the selected coupling cost. It gives an $O(n^{-1/2})$ upper bound on $\W$, without identifying its exact value or optimal rate.

This single-step example has no downstream slack: $\tr R$ measures variation outside the selected Gaussian component, not intrinsic non-Gaussianity. Small residuals suffice for accuracy, but a large allowance does not prove inaccuracy.

\section{Conditional Covariance Control for Identity Layers}\label{sec:conditional-covariance}
For identity activation, conditioning on the Gaussian layer parameters gives another route to the same moment Gaussian. The preceding averaging family is controlled by concentration of its random conditional variance. The next result extends this observation to multivariate outputs, without changing the Gaussian closure rule.

\begin{theorem}[Conditional covariance bound]\label{th:conditional-covariance}
Let $Z\sim\N(m,C)$ be independent of the jointly Gaussian vector $\theta=(\operatorname{vec}W,b)$, and set $Y=WZ+b$. Define
\begin{align}
 \mu_\theta&=Wm+b,\qquad C_\theta=WCW^\top,\nonumber\\
 \overline C&=\E C_\theta,\qquad J=\Cov(\mu_\theta).
 \label{eq:conditional-quantities}
\end{align}
The moment Gaussian is $Q=\N(Mm+\beta,J+\overline C)$, and
\begin{equation}\label{eq:conditional-covariance-bound}
 \W^2(\Law(Y),Q)
 \leq\eta_{\rm cond}^2:=\E\bures^2(C_\theta,\overline C).
\end{equation}
The bound permits singular $C,C_\theta,\overline C$ and within-layer weight--bias correlations. Its expectation is finite.
\end{theorem}
\begin{proof}
Conditional on $\theta$, $X_\theta:=W(Z-m)$ is centered Gaussian with covariance $C_\theta$. Couple it optimally to a centered Gaussian $H_\theta$ with covariance $\overline C$, using Proposition~\ref{pre:gaussian}. The conditional target law $\N(0,\overline C)$ is the same for every $\theta$. Consequently $H_\theta$ is independent of $\theta$, although its coupling to $X_\theta$ depends on $\theta$. A measurable conditional construction, including singular covariances, is given in Appendix~\ref{app:conditional-construction}.

The vector $\mu_\theta$ is a Gaussian affine function of the layer parameters. Thus $\mu_\theta+H_\theta$ is Gaussian with mean $Mm+\beta$ and covariance $J+\overline C$. Total covariance gives these same moments for $Y$. In this coupling the conditional means cancel, and therefore
\[
 \E\|Y-(\mu_\theta+H_\theta)\|^2
 =\E\|X_\theta-H_\theta\|^2
 =\E\bures^2(C_\theta,\overline C).
\]
Taking the Wasserstein infimum proves the bound. Its integrand is nonnegative and at most $\tr C_\theta+\tr\overline C$, by the independent Gaussian coupling. Hence its expectation is at most $2\tr\overline C<\infty$.
\end{proof}

For the width family, $C_\theta=V_n$ and $\overline C=1$, recovering the vanishing gamma-ratio allowance. Deterministic weights give constant conditional covariance and zero allowance. Although $\mu_\theta$ can correlate with $C_\theta$, the constant conditional target law makes its centered noise independent of the Gaussian mean.

\begin{corollary}[Combining complementary local bounds]\label{cor:combined-allowance}
On the same exact-moment GMC trajectory, define
\[
 \eta_k^{\rm comb}=
 \begin{cases}
 \min\{\eta_{k,\rm ref},\eta_{k,\rm cond}\},
       &\sigma_k\text{ is identity},\\
 \eta_{k,\rm ref},&\text{otherwise}.
 \end{cases}
\]
Then $B_1^{\rm comb}=0$ and
\begin{equation}\label{eq:combined-recurrence}
 B_{k+1}^{\rm comb}=L_kB_k^{\rm comb}+\eta_k^{\rm comb}
\end{equation}
satisfy $\W(p_k,q_k)\leq B_k^{\rm comb}$ and $B_k^{\rm comb}\leq B_{k,\rm ref}$. The returned Gaussian is unchanged. The numerical discrepancy term $\varepsilon_k$ in Proposition~\ref{th:numerical} may be added to this recurrence, provided both local allowances are valid under the current incoming numerical Gaussian.
\end{corollary}
\begin{proof}
For an identity layer, Theorems~\ref{th:local} and~\ref{th:conditional-covariance} bound the distance from the same propagated assumed law to the same moment Gaussian. Their minimum is therefore a valid local bound. The proof of Theorem~\ref{th:global} applies with this local term, and comparison of the nonnegative recurrences yields the stated ordering. The same replacement applies to the three comparisons in Proposition~\ref{th:numerical}.
\end{proof}

Evaluating $\eta_{\rm cond}$ requires a nonlinear covariance-distance expectation and may be costly. An empirical average is not automatically an upper bound: validated use must control expectation, moment and arithmetic errors. The theorem is specific to identity layers, whose conditional outputs are Gaussian.

\begin{proposition}[An analytic upper bound from covariance fluctuations]\label{prop:covariance-fluctuation-upper}
In Theorem~\ref{th:conditional-covariance}, suppose $\overline C\succ0$ and define $\mathcal V_C=\E\|C_\theta-\overline C\|_{\rm F}^2$. Then
\begin{equation}\label{eq:covariance-fluctuation-upper}
 \eta_{\rm cond}^2\leq
 \min\left\{2\tr\overline C,
       \frac{\mathcal V_C}{\lambda_{\min}(\overline C)}\right\}.
\end{equation}
For singular $\overline C$, the same statement applies on its positive covariance support; if $\overline C=0$, the conditional allowance is zero.
\end{proposition}
\begin{proof}
Let $A=C_\theta^{1/2}$, $B=\overline C^{1/2}$, and $X=A-B$. Coupling the two centered Gaussians through the same standard Gaussian gives $\bures^2(C_\theta,\overline C)\leq\|X\|_{\rm F}^2$. The identity
\[
 AX+XB=C_\theta-\overline C
\]
and orthogonal diagonalizations of $A,B$ show that every entry of the transformed $X$ is divided by an eigenvalue sum at least $\sqrt{\lambda_{\min}(\overline C)}$. Thus
\[
 \|X\|_{\rm F}^2\leq
 \frac{\|C_\theta-\overline C\|_{\rm F}^2}
      {\lambda_{\min}(\overline C)}.
\]
Take expectations and combine with the independent-coupling bound $2\tr\overline C$ from Theorem~\ref{th:conditional-covariance}. If $v\in\ker\overline C$, then $\E[v^\top C_\theta v]=0$ with a nonnegative integrand, hence $C_\theta v=0$ almost surely. A finite basis of the null space gives a common covariance support almost surely, on which the preceding argument applies. When $\overline C=0$, all conditional covariances vanish.
\end{proof}

Gaussian fourth moments make the numerator explicit. Let $w=\operatorname{vec}W$ have mean $\mu$ and covariance $\Sigma$, let $P_ow$ extract weight row $o$ transposed, and set $A_{op}=\tfrac12(P_o^\top CP_p+P_p^\top CP_o)$. Since $(C_\theta)_{op}=w^\top A_{op}w$,
\begin{equation}\label{eq:gaussian-covariance-fluctuations}
 \mathcal V_C=\sum_{o,p}\{2\tr(A_{op}\Sigma A_{op}\Sigma)
              +4\mu^\top A_{op}\Sigma A_{op}\mu\}.
\end{equation}
Indeed, expanding $w=\mu+\xi$ separates centered linear and quadratic terms; their covariance vanishes by Gaussian third moments and their variances are the displayed terms. Restrict to positive covariance support if needed. This analytic upper bound can replace $\eta_{\rm cond}$ in Corollary~\ref{cor:combined-allowance}, but may be conservative for small positive covariance eigenvalues.

\section{Consequences for Predictive Quantities}\label{sec:prediction}

Let $P$ be the exact output-logit law and $Q$ its Gaussian approximation,
with a valid error bound $\W(P,Q)\leq B$. A distributional bound becomes
useful for prediction through the following observable estimate.
\begin{proposition}[Control of Lipschitz observables]\label{use:observable}
For any real-valued $L_f$-Lipschitz function $f$ in the Euclidean norm,
\begin{equation}
 |\E_P f-\E_Q f|\leq L_f B.\label{use:eq:observable}
\end{equation}
\end{proposition}
\begin{proof}
For every coupling $(U,V)$ of $P,Q$,
$|\E f(U)-\E f(V)|\leq L_f\E\|U-V\|
\leq L_f\sqrt{\E\|U-V\|^2}$. Infimizing over couplings and using
$\W(P,Q)\leq B$ proves the estimate.
\end{proof}
It applies, for example, to a linear regression summary
$f(z)=a^\top z$ with $L_f=\|a\|$. For classification, let
$s_c(z)=e^{z_c}/\sum_{j=1}^{J}e^{z_j}$ be the softmax probability of class
$c$ among $J\geq2$ classes, and define the posterior predictive
probabilities $\pi_c^P=\E_P s_c$ and $\pi_c^Q=\E_Q s_c$.

\begin{proposition}[Predictive probability and decision guarantees]
\label{use:predictive}
With $\delta=B/(2\sqrt2)$,
\begin{equation}
 |\pi_c^P-\pi_c^Q|\leq\delta\quad\text{for every }c.
 \label{use:eq:probability}
\end{equation}
If $c_*$ is the unique largest coordinate of $\pi^Q$ and
\begin{equation}
 \pi_{c_*}^Q-\max_{j\ne c_*}\pi_j^Q>2\delta,
 \label{use:eq:decision}
\end{equation}
then $c_*$ is also the unique largest coordinate of $\pi^P$.
For a label $y$ satisfying $\pi_y^Q>\delta$, the posterior predictive
negative log-likelihoods obey
\begin{equation}
 \big|{-\log\pi_y^P}-({-\log\pi_y^Q})\big|
 \leq\log\frac{\pi_y^Q}{\pi_y^Q-\delta}.
 \label{use:eq:predictive-nll}
\end{equation}
\end{proposition}
\begin{proof}
For $p=s(z)$, $\nabla s_c=p_c(e_c-p)$, and
\[
 \|\nabla s_c\|^2=p_c^2\{(1-p_c)^2+\sum_{j\ne c}p_j^2\}
 \leq2p_c^2(1-p_c)^2\leq\tfrac18.
\]
Thus $s_c$ is $1/(2\sqrt2)$-Lipschitz, proving~\eqref{use:eq:probability}. The decision condition gives $\pi_{c_*}^P-\pi_j^P\geq\pi_{c_*}^Q-\pi_j^Q-2\delta>0$. For $a=\pi_y^Q>\delta$, the probability bound gives $a-\delta\leq\pi_y^P\leq a+\delta$, so
\[
 |\log\pi_y^P-\log a|
 \leq\max\{\log[a/(a-\delta)],\log[(a+\delta)/a]\}
 =\log[a/(a-\delta)].
\]
The last equality follows from $a^2\geq(a-\delta)(a+\delta)$.
\end{proof}

These bounds concern predictive quantities averaged over the parameter law.
For a computed predictive vector $\widehat\pi^Q$ with a rigorously valid uniform integration allowance $\rho$, the triangle inequality gives
\begin{equation}\label{use:eq:computed-probability}
 \max_c|\pi_c^P-\widehat\pi_c^Q|\leq\delta+\rho.
\end{equation}
The decision and NLL statements then use $\widehat\pi^Q$ and $\delta+\rho$. The distributional allowance $B$ must also include the numerical moment discrepancies in~\eqref{th:eq:numrecurrence}.

\section{Experiments}\label{sec:experiments}
We examine three questions: when the local bounds detect Gaussian approximation, how conservative their depth propagation is, and what accuracy--cost tradeoff GMC offers on trained networks. Controlled scalar studies use full one-dimensional Wasserstein distance. Classification uses both full ten-dimensional empirical $W_2$ and empirical sliced distances, together with predictive metrics. Regression and classifier entries average inputs within each of three posterior networks, then report mean $\pm$ sample standard deviation across networks.

\subsection{Sharpness and Averaging}\label{sec:sharpness-experiments}
We evaluate the identity, positive-margin ReLU, and threshold families from Section~\ref{sec:sharpness} at $\epsilon=2^{-j}$, $j=1,\ldots,8$. The averaging family uses widths $n\in\{1,2,4,8,16,32,64,128,256,1024\}$. Scalar population distances are evaluated by numerical CDF inversion and quantile integration, with orders 512 and 1024. Independent samples provide a separate resolution check; they are not used to infer rates below their sampling scale. Appendix~\ref{app:scalar-numerics} gives the integration details.

\begin{figure}[!htbp]
\centering\includegraphics[width=\textwidth]{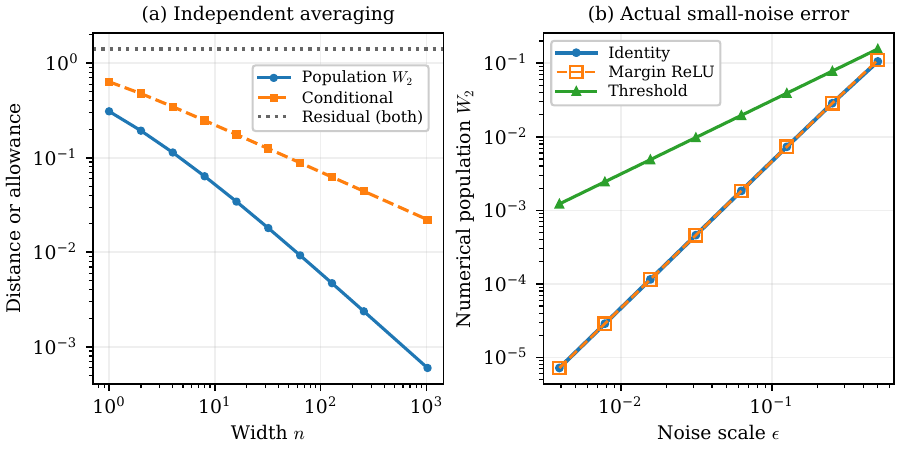}
\caption{Scalar sharpness and averaging. Left: population distance and conditional and residual allowances for the variance-one averaging law. Right: three small-noise families; identity (solid circles) and margin ReLU (dashed open squares) nearly coincide. }\label{fig:sharpness-revised}
\end{figure}

Figure~\ref{fig:sharpness-revised}(b) gives a fitted distance exponent 1.9994 for both quadratic families over $\epsilon\leq1/16$, versus one at a threshold. At $\epsilon=1/256$, the identity distance is $7.193\times10^{-6}$, or $0.4714\epsilon^2$; the positive-margin result agrees to reported precision. The independent repeat scale $1.731\times10^{-5}$ exceeds that population-integration estimate. In the width study, the distance decreases from 0.3095 to $5.965\times10^{-4}$, with fitted slope $-0.9842$ over $n\geq32$, while residual allowances remain $\sqrt2$. The conditional allowance reaches 0.0221. Doubling integration order changes distances by at most 0.073\%.

\subsection{Local Covariance Concentration and Depth Propagation}\label{sec:controlled}
Seven identity-layer families test the conditional bound at widths 4, 16, and 64 with three seeds: isotropic weights, nonzero means, weight--bias correlation, anisotropic or rank-two input covariance, and full or partial common factors. Output widths are one, two, or four. Three scrambled-Sobol integrations at 512, 2,048, and 8,192 parameter draws estimate the expectation against the analytic target covariance. We also evaluate Proposition~\ref{prop:covariance-fluctuation-upper}.

\begin{table}[!htbp]
\centering\footnotesize
\begin{tabular}{lrrrrr}
\toprule
Family & $r$ & Residual & Conditional & Fluctuation & Score \\
\midrule
Independent isotropic & 1 & 1.414 & 0.088 & 0.177 & 0.012 \\
Nonzero means & 2 & 0.622 & 0.094 & 0.204 & 0.008 \\
Weight--bias correlation & 2 & 0.623 & 0.154 & 0.394 & 0.019 \\
Anisotropic covariance & 4 & 1.822 & 0.296 & 0.610 & 0.015 \\
Rank-two input & 4 & 1.485 & 1.040 & 1.862 & 0.120 \\
Common factor & 1 & 1.414 & 0.636 & 1.414 & 0.312 \\
Partial common factor & 1 & 1.414 & 0.300 & 0.723 & 0.108 \\
\bottomrule
\end{tabular}
\caption{Conditional covariance study at input width 64, averaged over three numerical seeds. Residual, conditional, and fluctuation columns concern the same moment Gaussian. The score is empirical full scalar $W_2$ for scalar output and a 16-direction empirical sliced distance for vector output. The conditional column estimates an expectation; the fluctuation column evaluates an analytic upper-bound formula.}\label{tab:conditional-revised}
\end{table}

Table~\ref{tab:conditional-revised} reports the width-64 results. The isotropic conditional estimate decreases from 0.3464 at width 4 to 0.0884 at width 64, compared with the constant residual allowance $\sqrt2$. A fully shared scalar factor retains a conditional estimate near 0.636 and empirical distance near 0.310 as width grows. A low-rank input and persistent shared weight uncertainty likewise need not concentrate. Width alone is insufficient; effective independent averaging and the input covariance structure matter. The largest conditional-allowance change from 2,048 to 8,192 integration points is 0.00241. Appendix~\ref{app:new-experiment-protocol} specifies the covariance families and integration checks.

\begin{figure}[!htbp]
\centering\includegraphics[width=\textwidth]{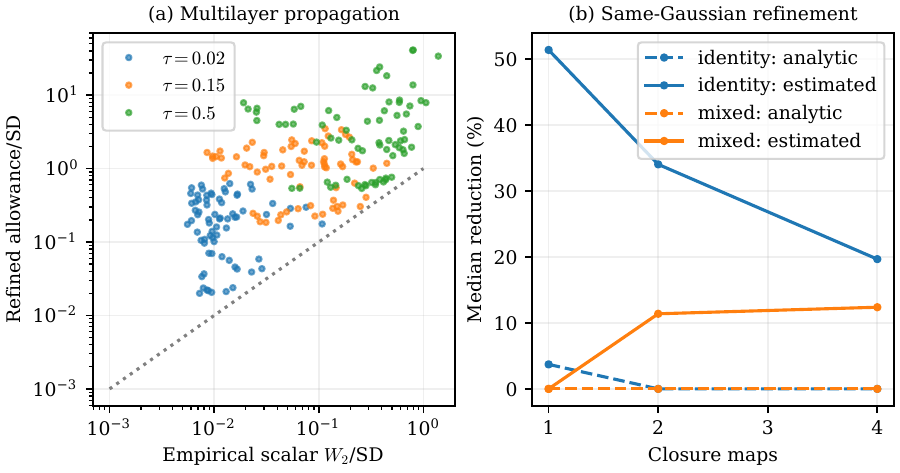}
\caption{Distinct sources of conservatism. Left: the all-ReLU grid compares the accumulated allowance with empirical scalar distance using the same output scale. Right: identity and mixed networks compare the conditional combinations along an unchanged Gaussian trajectory; medians include zero gains. ``Estimated'' uses a numerical conditional expectation.}\label{fig:propagation-revised}
\end{figure}

We distinguish depth amplification from this local mechanism. An all-ReLU scalar-output grid has widths $h\in\{4,8\}$, closure counts $K\in\{1,2,4,8\}$, uncertainty scales $\tau\in\{0.02,0.15,0.5\}$, common-factor correlations $\rho\in\{0,0.5,1\}$, and three mean-network seeds, giving 216 networks. Mean weight matrices have operator norm 0.8; marginal weight and bias standard deviations are $\tau/\sqrt d$ and $0.2\tau$. Fresh layer blocks are independent, with within-layer correlation generated by one common Gaussian factor. Two 65,536-draw streams are compared directly with the continuous GMC Gaussian using~\eqref{eq:controlled-quantile}. Figure~\ref{fig:propagation-revised}(a) and Table~\ref{tab:controlled-grid} show that the normalized refined allowance ranges from 0.0200 to 41.19 and is below one output standard deviation in 117 of 216 networks. The largest reference-resolution change is 0.587 output standard deviations in a strongly correlated tail-sensitive case. Appendix~\ref{app:controlled-protocol} gives the construction and resolution checks.

A second grid isolates the complementary bound: widths 4 and 16, closure counts 1, 2, and 4, identity or alternating identity--ReLU activations, uncertainty 0.05 or 0.3, the same three correlations, and three seeds. These 216 networks compare allowances along the same GMC trajectory. Figure~\ref{fig:propagation-revised}(b) shows that the cheap analytic combination improves 43 allowances, with zero median improvement over all networks. Substituting the numerical conditional-expectation estimate improves 180 allowances, with median reduction 17.4\%. The analytic branch has no gain on the mixed-activation networks in this grid. Tightening moment quadrature changes the final Gaussian by at most $1.10\times10^{-13}$ in Gaussian $W_2$. Appendix~\ref{app:new-experiment-protocol} describes both grids; the estimated combination includes expectation-estimation error.

\subsection{Regression: Covariance Preservation and Propagation Slack}
\label{sec:regression-new}
We evaluate six fixed variational posteriors: three training seeds each
on Concrete Compressive Strength~\citep{concrete1998} and Energy
Efficiency~\citep{energy2012}. All have two hidden ReLU layers of width 32,
eight inputs, and respectively one or two outputs. The data splits group
identical feature rows, reserve approximately 20\% of groups for testing,
and use approximately 10\% of the remainder for validation. Input and target
standardization use fitting data only. Concrete contains 745 fitting, 82
validation, and 203 test rows. The posterior networks are held fixed throughout the approximation comparison. The previously inspected test sets make this an exploratory evaluation.

Each posterior is evaluated at 24 equally spaced test-array positions, with two independent 32,768-draw references and nested 8,192-draw resolution checks. Separate 2,048-draw streams construct a fitted Gaussian and direct empirical law. The diagonal ablation drops off-diagonal preactivation covariance after each affine layer; the full-covariance theorem does not apply to it without extra terms. These fixed-resolution comparisons do not impose equal computation budgets. Concrete uses scalar $W_2$; Energy averages two marginal distances, not joint two-dimensional $W_2$. Gaussian scores use~\eqref{eq:controlled-quantile}. Energy has 552 fitting, 62 validation, and 154 test rows.

\begin{table}[!htbp]
\centering\small

\begin{tabular}{@{}lcc@{}}
\toprule
Approximation & Concrete & Energy (marginals) \\
\midrule
Full-covariance GMC & $0.00366 \pm 0.00051$ & $0.00316 \pm 0.00035$ \\
Diagonal-covariance ablation & $0.01927 \pm 0.00158$ & $0.00470 \pm 0.00072$ \\
Gaussian fitted to 2,048 draws & $0.00560 \pm 0.00099$ & $0.00349 \pm 0.00028$ \\
Direct MC, 2,048 draws & $0.00748 \pm 0.00084$ & $0.00302 \pm 0.00017$ \\
\midrule
Reference versus independent repeat & $0.00268 \pm 0.00031$ & $0.00119 \pm 0.00006$ \\
\bottomrule
\end{tabular}
\caption{Regression evaluations: scalar empirical-reference $W_2$ in training-standardized target units. Concrete has one output; Energy averages its two scalar marginal distances. Each entry uses 24 inputs per network. The two independent references each contain 32,768 draws.}\label{tab:regression-new}
\end{table}

Discarding covariance increases the measured distance from 0.00366 to 0.01927 on Concrete and from 0.00316 to 0.00470 on Energy, with final means unchanged to numerical precision. Increasing the reference from 8,192 to 32,768 draws lowers GMC's Concrete score from 0.00510 to 0.00366 and Energy's from 0.00332 to 0.00316; sampling therefore contributes materially. Direct MC has a slightly lower Energy score.

Refined allowances average $0.603\pm0.174$ and $0.602\pm0.023$, versus basic allowances $0.845\pm0.241$ and $0.846\pm0.033$, on Concrete and Energy. The mean refined-allowance/output-standard-deviation ratios are 3.23 and 12.32, showing substantial propagation slack. Energy's joint allowance also bounds either scalar marginal by 1-Lipschitz projection. The observed discrepancies in the 1-Lipschitz latent absolute loss $\E|Z-y|$ are 0.00102 and 0.00067; these sampling comparisons exclude observation noise.

\FloatBarrier

\subsection{Five-data set Classification Benchmark}\label{sec:classification-five}
We compare MNIST~\citep{lecun1998}, Fashion-MNIST~\citep{fashion2017}, KMNIST~\citep{clanuwat2018}, Optdigits~\citep{optdigits1998}, and CIFAR-10~\citep{krizhevsky2009}. The classification study uses three independently trained mean-field Gaussian posterior networks per data set. The fitting/validation counts are 54,000/6,000 for the three 28-by-28 image data sets, 45,000/5,000 for CIFAR-10, and 3,440/383 for Optdigits. The study spans handwritten digits, clothing, historical Japanese characters, writer-separated low-resolution digit features, and natural RGB images.

All networks have two hidden ReLU layers and ten outputs. Hidden width is 64 except for the existing width-32 Optdigits posteriors. MNIST, Fashion-MNIST, and KMNIST use $28\times28$ grayscale pixels; CIFAR-10 retains $32\times32$ RGB pixels, flattened in channel-first order; Optdigits has 64 block-count features. Pixels are divided by 255, and Optdigits features by 16. No image augmentation is used. Official test data are kept separate from a stratified 10\% validation split of the official training data. Each evaluation uses a fixed class-balanced 1,000-input official-test subset. Previously inspected MNIST, Fashion-MNIST, and Optdigits data make this an exploratory cross-data set revision; KMNIST and CIFAR-10 are newly trained and evaluated under the fixed protocol.

Training uses expected classification NLL plus $\mathrm{KL}(q\Vert p)/N$, local reparameterization, Adam at $10^{-3}$, batches of 512, and at most 40 epochs; validation predictive NLL with 32 draws selects checkpoints every two epochs. Optdigits retains width 32, batch 128 and at most 200 epochs. Appendix~\ref{app:five-protocol} gives priors, splits and seeds. Every approximation receives the same fitted parameter law.

The comparison includes GMC, our NumPy reimplementation of the Adams grid-signature GMM (Algorithms~1--3 in \citealp{adams2026}; Appendix~\ref{app:repro}), a conditional scrambled-Sobol mixture, a Gaussian fitted to network samples, and direct MC. The conditional Sobol baseline samples hidden Gaussian transitions with scrambled Sobol nodes~\citep{owen1997} and integrates the final affine Gaussian layer analytically, returning a mixture with diagonal conditional covariance. It retains variation between hidden states rather than Gaussianizing each hidden law. This mixture baseline is distinct from the identity-layer conditional bound, which assesses one unchanged Gaussian. The fitted Gaussian uses the full empirical output covariance; direct MC retains its actual samples with implicit equal weights.

For each data set and method family, one configuration minimizes mean validation raw-logit empirical sliced distance subject to at most 100\,ms mean warm construction time on a fixed timing subset. Thirty common validation inputs, three per class, are shared across training seeds for fidelity scoring. Timing eligibility uses the first three of these inputs, with three warm serial repetitions per posterior; the same subset is used for every method. The candidate sets comprise the 14 Adams signature/compression pairs in Appendix~\ref{app:repro}, Sobol mixture sizes $16,64,256,1024$, and source counts $512,2048$ for each sampling control; GMC has one fixed procedure. All selections are saved before test evaluation. This common eligibility criterion does not imply equal tuning cost or a hard per-input deadline. Actual test times are reported separately. Selected Adams settings are $(64,1)$ for MNIST, Fashion-MNIST and KMNIST, $(128,1)$ for Optdigits, and $(64,5)$ for CIFAR-10. Every data set selects 1,024 Sobol components and 2,048 source draws for each sampling control.

\begin{figure}[!htbp]
\centering\includegraphics[width=\textwidth]{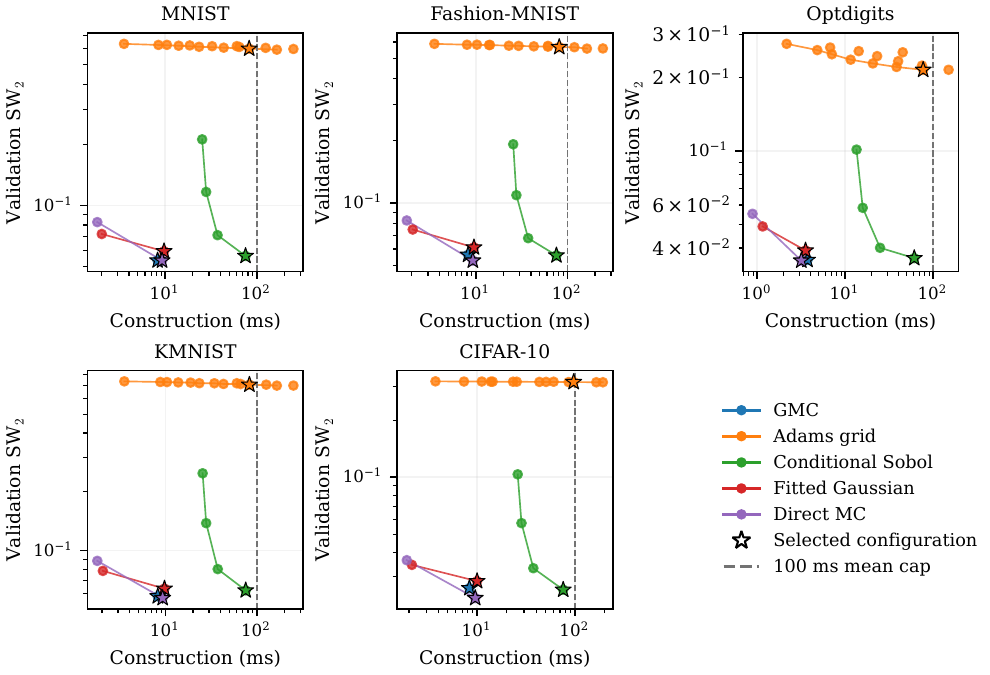}
\caption{Validation error--time results for all evaluated configurations. Stars mark the family-wise choices under the 100\,ms mean construction cap. Points retain settings outside the cap; lines connect within-family nondominated evaluated settings. Scores and times average the same three trained posteriors, with the sampling and timing subsets specified in Appendix~\ref{app:five-protocol}.}\label{fig:validation-tradeoff}
\end{figure}

\emph{Validation error--time tradeoff.}
Figure~\ref{fig:validation-tradeoff} displays all 23 evaluated configurations per data set, including those outside the 100\,ms cap. Increasing the Adams grid budget can improve its mean validation score, although the improvement beyond the selected setting is small on this grid. The best unrestricted Adams scores are 0.594, 0.558, 0.215, 0.701, and 0.317 for MNIST, Fashion-MNIST, Optdigits, KMNIST, and CIFAR-10, respectively; their mean construction times are 165.9, 163.5, 77.0, 166.1, and 192.2\,ms. Thus the observed gap is present across the evaluated Adams tradeoff, rather than being created solely by discarding settings above 100\,ms. The supplement contains all 115 family/configuration/data-set results. These statements concern this candidate grid and implementation.

Prediction is evaluated on 1,000 inputs per network and sliced-distance fidelity on 100 class-balanced common inputs. Each input has two independent 4,096-draw exact pointwise network references. A continuous candidate supplies 4,096 integration draws; direct MC uses its actual retained support without resampling. Predictive probabilities average softmax over output draws, rather than applying softmax to the output mean. The reported label metrics are NLL, accuracy, multiclass Brier score, and 15-bin equal-width confidence ECE. Predictive-probability discrepancy is the $\ell_1$ distance from the concatenated reference streams.

For fixed unit directions $\theta_j$, we report
\begin{equation}\label{eq:sw}
 \widehat{\mathrm{SW}}_2(P_n,Q_m)
 =\left\{\frac1{64}\sum_{j=1}^{64}
 W_2^2\bigl((\theta_j^\top)_\#P_n,(\theta_j^\top)_\#Q_m\bigr)\right\}^{1/2}.
\end{equation}
The empirical quantile integral handles unequal sample counts exactly in real arithmetic. Raw-logit directions are 64 fixed normalized Gaussian vectors. We additionally evaluate contrast-logit directions $\widetilde\theta_j=P\theta_j/\|P\theta_j\|$, where $P=I-\mathbf1\mathbf1^\top/10$, because a common logit shift leaves softmax unchanged. The two candidate-to-reference distances are averaged; independent reference-repeat distances are reported without subtraction. These are empirical sliced statistics, distinct from population full-dimensional $W_2$.

Construction and predictive integration are timed separately in randomized, warm, serial measurements on three test inputs per posterior, with three repetitions and one BLAS thread. GMC computes its moment path and both allowances in one forward pass. Fitting times include source generation. Reference generation, data loading, scoring, and training are excluded. Storage counts retained float64 law arrays, with exact diagonal packing reported when applicable and $1\,\mathrm{KiB}=1024$ bytes; it excludes working memory and process resident memory. The processor is an AMD Ryzen 7 5800U; software versions are Python 3.12.4, NumPy 1.26.4, SciPy 1.13.1, and CPU PyTorch 2.4.1 for training.
\begin{table}[!htbp]
\centering\footnotesize
\begin{tabular}{llrrrr}
\toprule
Dataset & Method & Raw SW$_2$ & Prob. $\ell_1$ & Build (ms) & KiB \\
\midrule
MNIST & GMC & $0.041\pm0.003$ & $0.002\pm0.000$ & $8.2\pm0.3$ & 0.87 \\
 & Adams GMM & $0.628\pm0.031$ & $0.042\pm0.004$ & $83.0\pm1.0$ & 10.50 \\
 & Conditional Sobol & $0.046\pm0.003$ & $0.002\pm0.000$ & $75.1\pm0.3$ & 168.00 \\
 & Fitted Gaussian & $0.049\pm0.003$ & $0.003\pm0.000$ & $9.7\pm0.1$ & 0.87 \\
 & Direct MC & $0.048\pm0.003$ & $0.002\pm0.000$ & $9.4\pm0.2$ & 160.00 \\
\midrule
Fashion-MNIST & GMC & $0.040\pm0.003$ & $0.003\pm0.000$ & $8.1\pm0.1$ & 0.87 \\
 & Adams GMM & $0.544\pm0.046$ & $0.066\pm0.008$ & $81.6\pm0.8$ & 10.50 \\
 & Conditional Sobol & $0.040\pm0.002$ & $0.003\pm0.000$ & $74.9\pm0.2$ & 168.00 \\
 & Fitted Gaussian & $0.047\pm0.004$ & $0.005\pm0.001$ & $9.8\pm0.2$ & 0.87 \\
 & Direct MC & $0.044\pm0.002$ & $0.004\pm0.000$ & $9.1\pm0.0$ & 160.00 \\
\midrule
Optdigits & GMC & $0.026\pm0.003$ & $0.002\pm0.000$ & $3.8\pm0.0$ & 0.87 \\
 & Adams GMM & $0.218\pm0.026$ & $0.026\pm0.005$ & $76.4\pm0.4$ & 21.00 \\
 & Conditional Sobol & $0.027\pm0.003$ & $0.002\pm0.000$ & $60.8\pm0.2$ & 168.00 \\
 & Fitted Gaussian & $0.031\pm0.003$ & $0.004\pm0.000$ & $3.4\pm0.0$ & 0.87 \\
 & Direct MC & $0.032\pm0.003$ & $0.003\pm0.000$ & $3.1\pm0.1$ & 160.00 \\
\midrule
KMNIST & GMC & $0.040\pm0.009$ & $0.005\pm0.001$ & $8.0\pm0.0$ & 0.87 \\
 & Adams GMM & $0.667\pm0.171$ & $0.099\pm0.032$ & $82.1\pm0.8$ & 10.50 \\
 & Conditional Sobol & $0.045\pm0.010$ & $0.005\pm0.001$ & $74.7\pm0.4$ & 168.00 \\
 & Fitted Gaussian & $0.047\pm0.010$ & $0.007\pm0.001$ & $9.7\pm0.2$ & 0.87 \\
 & Direct MC & $0.046\pm0.009$ & $0.006\pm0.001$ & $9.1\pm0.1$ & 160.00 \\
\midrule
CIFAR-10 & GMC & $0.019\pm0.005$ & $0.005\pm0.001$ & $8.2\pm0.0$ & 0.87 \\
 & Adams GMM & $0.295\pm0.080$ & $0.074\pm0.031$ & $97.1\pm13.5$ & 24.30 \\
 & Conditional Sobol & $0.019\pm0.004$ & $0.005\pm0.001$ & $75.4\pm0.6$ & 168.00 \\
 & Fitted Gaussian & $0.022\pm0.006$ & $0.008\pm0.002$ & $9.9\pm0.2$ & 0.87 \\
 & Direct MC & $0.019\pm0.004$ & $0.006\pm0.001$ & $9.4\pm0.1$ & 160.00 \\
\bottomrule
\end{tabular}
\caption{Five-data set approximation and resource comparison under validation-only selection. Sliced distances average 100 test inputs per posterior; probability errors average 1,000. Times include native bound work; exact diagonal packing is used for the displayed retained size. }\label{tab:five-main}
\end{table}
\begin{table}[!htbp]
\centering\footnotesize
\begin{tabular}{llrrrr}
\toprule
Dataset & Method & NLL & Accuracy & Brier & ECE \\
\midrule
MNIST & GMC & $0.125\pm0.005$ & $96.50\pm0.26$ & $0.056\pm0.003$ & $0.030\pm0.003$ \\
 & Adams GMM & $0.113\pm0.008$ & $96.47\pm0.31$ & $0.052\pm0.005$ & $0.013\pm0.001$ \\
 & Target reference & $0.125\pm0.005$ & $96.47\pm0.25$ & $0.056\pm0.003$ & $0.030\pm0.004$ \\
\midrule
Fashion-MNIST & GMC & $0.384\pm0.002$ & $86.60\pm0.35$ & $0.199\pm0.001$ & $0.036\pm0.009$ \\
 & Adams GMM & $0.374\pm0.003$ & $86.53\pm0.38$ & $0.196\pm0.002$ & $0.022\pm0.005$ \\
 & Target reference & $0.384\pm0.003$ & $86.57\pm0.38$ & $0.199\pm0.001$ & $0.037\pm0.008$ \\
\midrule
Optdigits & GMC & $0.226\pm0.002$ & $93.57\pm0.29$ & $0.102\pm0.001$ & $0.061\pm0.002$ \\
 & Adams GMM & $0.215\pm0.002$ & $93.57\pm0.21$ & $0.099\pm0.001$ & $0.049\pm0.001$ \\
 & Target reference & $0.226\pm0.002$ & $93.57\pm0.29$ & $0.102\pm0.001$ & $0.061\pm0.002$ \\
\midrule
KMNIST & GMC & $0.478\pm0.006$ & $84.80\pm0.56$ & $0.214\pm0.001$ & $0.050\pm0.008$ \\
 & Adams GMM & $0.467\pm0.010$ & $85.10\pm0.36$ & $0.209\pm0.003$ & $0.024\pm0.002$ \\
 & Target reference & $0.478\pm0.006$ & $84.87\pm0.57$ & $0.214\pm0.002$ & $0.051\pm0.008$ \\
\midrule
CIFAR-10 & GMC & $1.583\pm0.016$ & $42.60\pm0.70$ & $0.706\pm0.007$ & $0.053\pm0.018$ \\
 & Adams GMM & $1.573\pm0.020$ & $42.73\pm1.50$ & $0.703\pm0.010$ & $0.039\pm0.016$ \\
 & Target reference & $1.583\pm0.016$ & $42.53\pm0.90$ & $0.706\pm0.007$ & $0.053\pm0.018$ \\
\bottomrule
\end{tabular}
\caption{Predictive metrics for GMC, Adams, and the target reference on 1,000 common inputs per posterior. All candidate configurations are selected for validation fidelity, without test-label tuning. Accuracy is percent. The target reference concatenates two independent 4,096-draw streams.}\label{tab:five-prediction}
\end{table}

Table~\ref{tab:five-main} gives GMC 8.4--16.8 times lower mean raw sliced scores than the selected Adams mixtures, with 10.1--20.2 times faster construction and 12.1--28.0 times less retained storage. Against conditional Sobol, GMC is 9.2--16.1 times faster and uses 193.7 times less storage, with comparable empirical scores. Its 888-byte law has the same storage as the fitted Gaussian. Direct MC integrates faster by averaging existing support and, on Optdigits, also constructs faster (3.10\,ms versus GMC's 3.78\,ms). The fitted Gaussian takes 3.37\,ms there.

GMC predictive integration takes 1.73--1.83\,ms, versus 3.72--6.19\,ms for Adams and 28.07--28.32\,ms for conditional Sobol. Contrast-logit scores remain close among GMC, Sobol, and sampling controls; their close empirical rankings do not establish population advantages. On CIFAR-10, Sobol's raw score is 0.0189 versus GMC's 0.0193, a difference requiring the resolution checks below.

GMC's predictive-probability discrepancy is 0.0019--0.0049, and its mean accuracy differs from the target reference by at most 0.07 percentage points (Table~\ref{tab:five-prediction}). Adams has lower label NLL on every data set despite larger sliced distances. Lower NLL does not imply higher classification accuracy: NLL evaluates assigned class probabilities, whereas accuracy depends only on the highest-probability class. Adams's reported mean accuracy is slightly lower than GMC's on MNIST and Fashion-MNIST, equal on Optdigits, and higher on KMNIST and CIFAR-10. Its likelihood advantage therefore does not consistently translate into an accuracy advantage.

\begin{table}[!htbp]
\centering\small
\begin{tabular}{lrrr}
\toprule
Dataset & Basic & Bures & Reduction (\%) \\
\midrule
MNIST & $3.156\pm0.381$ & $2.249\pm0.274$ & 28.7 \\
Fashion-MNIST & $4.487\pm0.791$ & $3.223\pm0.577$ & 28.2 \\
Optdigits & $0.936\pm0.201$ & $0.663\pm0.142$ & 29.1 \\
KMNIST & $3.184\pm1.174$ & $2.276\pm0.845$ & 28.5 \\
CIFAR-10 & $1.726\pm0.645$ & $1.236\pm0.469$ & 28.4 \\
\bottomrule
\end{tabular}
\caption{Same-law allowance refinement, averaged over 1,000 inputs per posterior. The basic and Bures calculations return identical Gaussian laws. The percentage is the reduction in the data set mean.}\label{tab:five-bounds}
\end{table}
Table~\ref{tab:five-bounds} reports a 28.1--29.1\% reduction in the mean allowance from Bures refinement across the five data sets. This improvement comes from the coupling calculation and retains the same Gaussian representation and storage.

\FloatBarrier

\subsection{Predictive Usefulness of the Ideal Bound}\label{sec:predictive-diagnostics}
We evaluate the conditions in Proposition~\ref{use:predictive} at all 1,000 test inputs of each posterior. Write $\widehat\delta_i=\widehat B_i/(2\sqrt2)$ for the saved refined allowance and $\widehat\pi_i$ for the 4,096-draw Gaussian predictive average. The decision diagnostic is $\widehat\pi_{i,(1)}-\widehat\pi_{i,(2)}>2\widehat\delta_i$, where $(1)$ and $(2)$ denote the two largest coordinates. The NLL diagnostic is $\widehat\pi_{i,y_i}>\widehat\delta_i$, with reported limit $\log\{\widehat\pi_{i,y_i}/(\widehat\pi_{i,y_i}-\widehat\delta_i)\}$. The reported values are plug-in estimates; the integration allowance in~\eqref{use:eq:computed-probability} is omitted.

\begin{table}[!htbp]
\centering\footnotesize
\begin{tabular}{lrrrrr}
\toprule
Dataset & Decision (\%) & Finite NLL (\%) & Median $\widehat\delta$ & 90th pct. & Median NLL limit\\
\midrule
MNIST & 1.0 & 81.4 & 0.795 & 0.990 & 1.613 \\
Fashion-MNIST & 0.3 & 22.3 & 1.130 & 1.601 & 1.702 \\
Optdigits & 87.8 & 96.5 & 0.231 & 0.297 & 0.298 \\
KMNIST & 11.3 & 46.3 & 0.864 & 1.162 & 1.056 \\
CIFAR-10 & 2.1 & 23.6 & 0.391 & 0.682 & 1.159 \\
\bottomrule
\end{tabular}
\caption{Plug-in predictive diagnostics over 3,000 evaluations per data set: 1,000 common inputs under each of the three posterior networks. Decision and finite-NLL percentages count their respective strict inequalities. Probability limits are per class and are shown without clipping at one. The last column is conditional on a finite NLL diagnostic.}\label{tab:predictive-diagnostics}
\end{table}

Optdigits is the principal informative decision regime (87.8\%); the other four data sets qualify on at most 11.3\% of inputs. The probability limits greatly exceed the observed predictive discrepancies, so the theorem's practical reach is limited by the propagated allowance.

\FloatBarrier
\subsection{Full-dimensional Classification Wasserstein Distance}\label{sec:full-w2-new}
We also evaluate full $W_2$ in the original ten-dimensional logit space, using a fixed class-balanced subset of ten inputs per posterior network. These are the first inputs in each class of the existing 100-input fidelity subset, ordered by evaluation index. The follow-up keeps all validation-selected approximation laws fixed. For equally weighted empirical measures $P_n=n^{-1}\sum_i\delta_{x_i}$ and $Q_n=n^{-1}\sum_i\delta_{y_i}$, we solve
\begin{equation}\label{eq:empirical-full-w2}
 W_2^2(P_n,Q_n)=\frac1n\min_{\pi\in\mathfrak S_n}
 \sum_{i=1}^n\|x_i-y_{\pi(i)}\|_2^2.
\end{equation}
The squared Euclidean assignment uses all ten coordinates, with no projection or entropy regularization. We use $n=512,1024,2048$ and average each candidate's distances to two independent network-reference clouds. At $n=2048$, direct MC uses its complete retained support; continuous candidates supply 2,048 independent samples. The smaller counts use nested prefixes, with MC points drawn without replacement from its support. Appendix~\ref{app:full-w2-protocol} gives the numerical protocol and resolution results.

\begin{table}[!htbp]
\centering\footnotesize\setlength{\tabcolsep}{3pt}
\begin{tabular}{lrrrrrr}
\toprule
Dataset & GMC & Adams & Sobol & Fitted & MC & Ref. repeat \\
\midrule
MNIST & $1.731\pm0.098$ & $2.500\pm0.153$ & $1.758\pm0.098$ & $1.738\pm0.101$ & $1.730\pm0.098$ & $1.729\pm0.097$ \\
Fashion-MNIST & $1.486\pm0.071$ & $2.230\pm0.167$ & $1.494\pm0.069$ & $1.485\pm0.070$ & $1.477\pm0.067$ & $1.479\pm0.070$ \\
Optdigits & $1.146\pm0.114$ & $1.273\pm0.134$ & $1.150\pm0.114$ & $1.148\pm0.113$ & $1.146\pm0.112$ & $1.145\pm0.114$ \\
KMNIST & $1.571\pm0.322$ & $2.361\pm0.564$ & $1.606\pm0.332$ & $1.573\pm0.318$ & $1.568\pm0.316$ & $1.566\pm0.317$ \\
CIFAR-10 & $0.536\pm0.092$ & $1.002\pm0.248$ & $0.542\pm0.094$ & $0.537\pm0.094$ & $0.531\pm0.089$ & $0.532\pm0.089$ \\
\bottomrule
\end{tabular}
\caption{Full ten-dimensional empirical $W_2$ on ten class-balanced inputs per posterior network, with 2,048 samples per distribution. Each candidate is scored against two independent references; the last column compares those references. All methods retain the configurations selected for the primary benchmark.}\label{tab:full-w2-main}
\end{table}

Table~\ref{tab:full-w2-main} gives GMC lower mean full empirical $W_2$ than Adams on all five data sets, by factors of 1.11--1.87. On MNIST, the scores are 1.731 for GMC and 2.500 for Adams. GMC's scores decrease by 14.3--15.5\% between 512 and 2,048 samples, and its 2,048-sample scores are 1.00--1.01 times the reference-repeat distances. Full empirical transport therefore retains substantial finite-sample variation; these scores are reported alongside the reference scale rather than identified with population $W_2$.

\FloatBarrier

\subsection{Uncertainty Stress Test and Numerical Resolution}\label{sec:stress-new}
To test whether conclusions depend on a narrow posterior-uncertainty regime, we preserve each trained mean network and multiply every parameter standard deviation by $0.25$, $1$, or $4$. These perturbations modify the fitted parameter laws. The study fixes 20 class-balanced test inputs per network and compares GMC, Adams, and the conditional Sobol mixture using the same nominal validation-selected configurations as in the primary benchmark. These settings are carried across perturbations without retuning against stress-test outcomes. Each case uses two independent 16,384-draw references and the same candidate integration count. The nominal 100\,ms eligibility rule is not asserted after perturbation. For empirical covariance $\widehat C$ of the concatenated references, the vector output scales are $s_{\rm raw}=\sqrt{\tr\widehat C}$ and $s_{\rm contrast}=\sqrt{\tr(P\widehat C P)}$. Raw and contrast sliced distances are divided by their respective scales.

\begin{figure}[!htbp]
\centering\includegraphics[width=\textwidth]{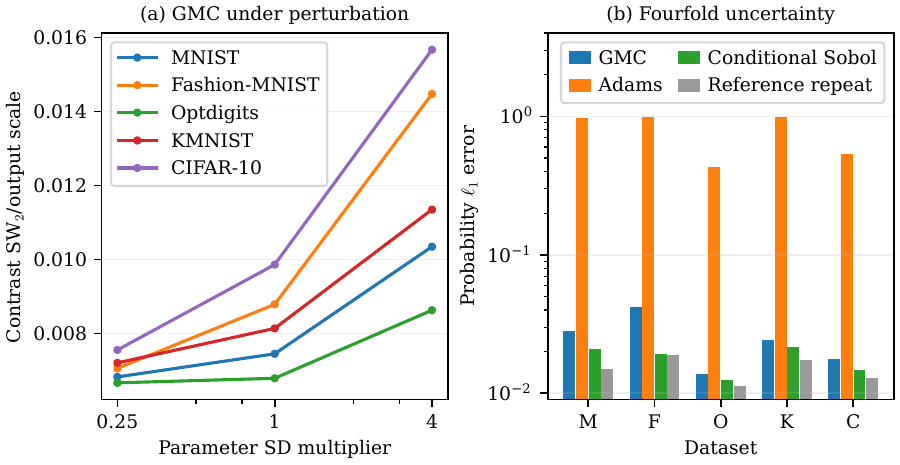}
\caption{Prespecified uncertainty perturbations. Left: GMC contrast-logit empirical sliced distance divided by the target contrast output scale, averaged equally over inputs and three posteriors. Right (log scale): predictive-probability discrepancies at fourfold parameter standard deviation, with the independent reference-repeat scale. Dataset labels M, F, O, K, and C denote MNIST, Fashion-MNIST, Optdigits, KMNIST, and CIFAR-10. Modified laws are evaluated against their own exact-network references.}\label{fig:stress-new}
\end{figure}

Figure~\ref{fig:stress-new}(a) show mean normalized GMC contrast distances of 0.009--0.016 at fourfold parameter standard deviation. The normalized GMC contrast distance increases across the tested multipliers on all five data sets.

At this perturbation, GMC's mean predictive-probability discrepancy ranges from 0.014 to 0.042, compared with 0.432--0.994 for Adams and 0.013--0.022 for conditional Sobol (Figure~\ref{fig:stress-new}(b)). The mixture configurations remain those selected at nominal uncertainty; Appendix~\ref{app:five-protocol} describes the follow-up evaluations.

A separate resolution study uses 20 fixed inputs per posterior, nested reference and mixture-integration counts $1,024$, $4,096$, and $16,384$, and three independent constructions for each stochastic family at the highest count. Direct MC always retains its selected support size; increasing the scoring-reference count does not create additional MC support points. Continuous Gaussian candidates are also compared directly with empirical projected laws by integrating Gaussian quantiles, eliminating candidate-Gaussian sampling. Construction repeats are scored separately rather than pooled into a larger mixture or empirical law.
\begin{table}[!htbp]
\centering\footnotesize
\begin{tabular}{lrrrr}
\toprule
Dataset & 1,024 & 4,096 & 16,384 & Continuous Gaussian \\
\midrule
MNIST & $0.075\pm0.005$ & $0.040\pm0.002$ & $0.023\pm0.001$ & $0.019\pm0.001$ \\
Fashion-MNIST & $0.073\pm0.004$ & $0.041\pm0.004$ & $0.027\pm0.004$ & $0.023\pm0.004$ \\
Optdigits & $0.051\pm0.005$ & $0.026\pm0.003$ & $0.014\pm0.002$ & $0.010\pm0.001$ \\
KMNIST & $0.074\pm0.015$ & $0.040\pm0.009$ & $0.024\pm0.006$ & $0.019\pm0.006$ \\
CIFAR-10 & $0.033\pm0.008$ & $0.019\pm0.006$ & $0.013\pm0.004$ & $0.011\pm0.004$ \\
\bottomrule
\end{tabular}
\caption{GMC sampling-resolution diagnostic on the same 20 inputs per posterior. The first three columns sample both the Gaussian candidate and exact-network reference; the last integrates the Gaussian projection quantile against the 16,384-draw empirical reference.}\label{tab:resolution-new}
\end{table}
Table~\ref{tab:resolution-new} shows that increasing the sample count from 1,024 to 16,384 reduces GMC's measured raw sliced scores on every data set. At the largest reference size, integrating the Gaussian candidate quantiles reduces the data set mean score by a further 10.6--26.2\% without changing the approximation law. Table~\ref{tab:five-repeat} reports independent reference-repeat scales, and Table~\ref{tab:stochastic-spread} reports repeated construction-and-scoring variability. The latter median normalized score standard deviations are 0.00043 for conditional Sobol, 0.00116 for the fitted Gaussian, and 0.00094 for direct MC. These checks identify sampling sensitivity in small between-method differences.

Two scalar controls compare representation accuracy: $s|T|$ from opposed gates and $sUV$, for independent standard normals $T,U,V$. Each of five fixed seeds $(11,23,37,53,71)$ sets $s=\exp(\xi)$ with $\xi\sim\N(0,0.15^2)$. Each law uses 30,000 independent draws per reference and candidate stream, and Adams signature budget 32 with compression cap 5. These fixed-resolution controls test representation capacity rather than equal running time; the threshold family is already characterized in the sharpness study.
\begin{table}[!htbp]
\centering\small
\begin{tabular}{lrrr}
\toprule
Target & Adams $B=32$ & GMC & Reference repeat \\
\midrule
Folded Gaussian & $0.053\pm0.003$ & $0.176\pm0.011$ & $0.011\pm0.002$ \\
Gaussian product & $0.030\pm0.003$ & $0.324\pm0.019$ & $0.033\pm0.005$ \\
\bottomrule
\end{tabular}
\caption{Distinct non-Gaussian scalar controls. Entries are mean $\pm$ sample standard deviation across five fixed output-scale seeds. The scalar score is empirical $W_2$, with an independent target-repeat distance. These are different target structures, not repeated representations of the same scalar law.}\label{tab:scalar-counterexamples}
\end{table}
Table~\ref{tab:scalar-counterexamples} shows that Adams improves the measured scalar $W_2$ from 0.176 to 0.053 for the folded Gaussian and from 0.324 to 0.030 for the Gaussian product. Folding restricts support, while the product has standardized fourth moment nine. These cases favor the mixture representation, reversing the trained-network ranking.

\FloatBarrier
\section{Discussion and Conclusion}\label{sec:discussion}
The orthogonal stochastic-layer residual yields finite-network $W_2$ bounds for full-covariance GMC, including correlated parameters, singular covariance, depth propagation, and numerical moment discrepancies. Scalar constructions establish an attained quadratic small-noise order and a first-order threshold obstruction. Width averaging can evade residual allowances; conditional covariance concentration gives a complementary identity-layer criterion.

The experiments separate representation accuracy from bound tightness. Full covariance improves regression fidelity, but depth recurrence can remain conservative. Bures refinement improves the allowance while retaining the same Gaussian. On the fixed classifier parameter laws, GMC is smaller and faster than the selected mixture baselines and more faithful than the evaluated Adams grid-signature implementation. Adams's lower label NLL does not consistently improve classification accuracy; the non-Gaussian scalar controls favor mixtures. Close GMC--Sobol comparisons remain sensitive to sampling resolution.

The predictive conditions are sufficient and often conservative; only Optdigits has a high decision-diagnostic rate. Future improvements should address trajectory-dependent propagation, conditional covariance concentration beyond identity layers, and validated numerical integration.

The versioned reproducibility supplement\footnote{\url{https://github.com/meazz2/GMC-Finite-SNNs}} contains implementation, fixed parameter laws and evaluation inputs, saved selections, per-input records, and the complete validation grid. The present experiments evaluate forward approximation rather than posterior-inference quality.


\appendix
\section{Gaussian Covariance Transport with Singular Laws}\label{app:transport-proof}
We prove Proposition~\ref{pre:gaussian}, including attachment to an existing Gaussian. Centering separates the squared mean difference. For centered marginals with covariances $K_0,K_1$, write $F=\Cov(X_1,X_0)$. A block covariance is positive semidefinite exactly when
\[
 F=K_1^{1/2}PK_0^{1/2},\qquad \|P\|_{\rm op}\leq1,
\]
where the converse is immediate from the block matrix with diagonal blocks $I$ and off-diagonal blocks $P,P^\top$; the forward direction follows from covariance Cauchy--Schwarz on the positive covariance supports. Every such block covariance is realized by a jointly Gaussian pair. For every coupling,
\begin{equation}\label{app:eq:coupling-cost}
 \E\|X_1-X_0\|^2=\tr K_0+\tr K_1-2\tr F.
\end{equation}
If $K_0^{1/2}K_1^{1/2}=U\operatorname{diag}(s_i)V^\top$, then
\[
 \tr F=\sum_i s_i(V^\top P U)_{ii}\leq\sum_i s_i
 =\tr[(K_0^{1/2}K_1K_0^{1/2})^{1/2}].
\]
The choice $P=VU^\top$ attains equality, proving~\eqref{eq:bures} over all couplings, including singular marginals.

For this optimal $F$, the support identity $F=FK_0^\dagger K_0$ follows because $F$ annihilates $\ker K_0$. The block-covariance quadratic form at $(-K_0^\dagger F^\top v,v)$ gives
\begin{equation}\label{app:eq:conditional-coupling}
 A_0=FK_0^\dagger,\qquad
 \Sigma_\zeta=K_1-FK_0^\dagger F^\top\succeq0.
\end{equation}
For $G_0\sim\N(\mu,K_0)$, let $\zeta\sim\N(0,\Sigma_\zeta)$ be independent of the full existing random construction. Then $G_* =\mu+A_0(G_0-\mu)+\zeta$ has covariance $K_1$ and cross covariance $F$ with $G_0$, hence attains the optimal cost. This proves the independent-innovation representation without inverting a singular covariance. \hfill$\square$

\section{Measurable Conditional Gaussian Transport}\label{app:conditional-construction}
For Theorem~\ref{th:conditional-covariance}, put $K_\theta=C_\theta$, $\overline K=\overline C$, and define
\[
 A_\theta=K_\theta^{1/2}\overline K^{1/2},\qquad
 P_\theta=A_\theta^\top(A_\theta A_\theta^\top)^{\dagger/2},\qquad
 F_\theta=\overline K^{1/2}P_\theta K_\theta^{1/2}.
\]
Square roots are continuous and pseudoinverses are Borel measurable, so these maps are measurable. An SVD $A_\theta=U\operatorname{diag}(s_i)V^\top$ gives $P_\theta=V\operatorname{diag}(\1_{s_i>0})U^\top$: it is a contraction attaining the optimal cross-covariance trace $\sum_i s_i$. Appendix~\ref{app:transport-proof} therefore gives
\[
 F_\theta=F_\theta K_\theta^\dagger K_\theta,\qquad
 S_\theta=\overline K-F_\theta K_\theta^\dagger F_\theta^\top\succeq0.
\]
For $X_\theta=W(Z-m)$ and a standard Gaussian $\xi$ independent of $(\theta,Z)$, set
\[
 H_\theta=F_\theta K_\theta^\dagger X_\theta+S_\theta^{1/2}\xi.
\]
Conditionally on $\theta$, the pair is an optimal Gaussian coupling and $H_\theta\sim\N(0,\overline K)$. This conditional marginal is constant, so $H_\theta$ is independent of $\theta$. The construction includes singular covariance and justifies the conditional coupling used in the theorem.

\section{Structured Layers and Shared Inputs}\label{sec:structured}

\subsection{Convolutional Layers with Shared Kernels}\label{sec:convolution}
Flatten the input and output feature maps into dimensions $d,r$. For fixed convolution geometry, write
\begin{equation}\label{conv:eq:operator}
 Y=W(\theta)\sigma(Z)+P_{\rm b}\gamma,\qquad
 W(\theta)=\sum_{a=1}^p\theta_aT_a,
\end{equation}
where $T_a$ places kernel coefficient $\theta_a$ at every application and $P_{\rm b}$ broadcasts channel biases. Grouped or depthwise convolutions restrict the channel pairs in $T_a$. Let the fresh Gaussian parameter vector $(\theta,\gamma)$ have mean $(\bar\theta,\bar\gamma)$ and covariance $\Sigma_{\rm par}$, with kernel block $\Sigma_\theta$. Define
\begin{equation}\label{conv:eq:design}
 M=\sum_a\bar\theta_aT_a,\qquad
 \mathcal H(u)=[T_1u\ \cdots\ T_pu\ P_{\rm b}].
\end{equation}
\begin{corollary}[Convolutional Gaussian closure]\label{conv:local}
For the activation moments and projection residual of Section~\ref{sec:theory}, the mean is $Mu+P_{\rm b}\bar\gamma$ and the covariance is $K_0+R$, where
\begin{align}
 K_0&=MDCDM^\top+\mathcal H(u)\Sigma_{\rm par}\mathcal H(u)^\top,\label{conv:eq:anchor}\\
 R&=MR_AM^\top+\sum_{a,b}(\Sigma_\theta)_{ab}T_aST_b^\top.\label{conv:eq:residual}
\end{align}
The moment Gaussian satisfies
\begin{equation}\label{conv:eq:bound}
 W_2(\Law(Y),Q)\leq\sqrt{\tr R+\bures^2(K_0,K_0+R)}\leq\sqrt{2\tr R}.
\end{equation}
\end{corollary}
\begin{proof}
The flattened weights and broadcast biases are a linear image of the Gaussian parameters. Substituting $\delta Wu+\delta b=\mathcal H(u)(\vartheta-\E\vartheta)$ and $\E[\delta W S\delta W^\top]=\sum_{a,b}(\Sigma_\theta)_{ab}T_aST_b^\top$ into Theorem~\ref{th:local} proves the result.
\end{proof}
Independent kernel coefficients reduce the interaction to $\sum_a\Var(\theta_a)T_aST_a^\top$, which need not be spatially diagonal: coefficients and biases are shared. The propagation factor uses
\begin{equation}\label{conv:eq:propagation}
 H=M^\top M+\sum_{a,b}(\Sigma_\theta)_{ab}T_a^\top T_b,\qquad
 L=\ell_\sigma\sqrt{\lambda_{\max}(H)}.
\end{equation}
Theorem~\ref{th:global} and Proposition~\ref{th:numerical} then apply unchanged.
\begin{corollary}[Deterministic linear maps]\label{conv:pooling}
For deterministic $P$, $W_2(P_\#P_0,P_\#Q_0)\leq\|P\|_{\rm op}W_2(P_0,Q_0)$. A Gaussian input remains Gaussian; deterministic average pooling adds no closure error.
\end{corollary}
\begin{proof}
Apply $\|P(U-V)\|\leq\|P\|_{\rm op}\|U-V\|$ to each coupling and use closure of Gaussian laws under linear maps.
\end{proof}

\subsection{Consistent Joint-Input Gaussian Laws}\label{app:process}
For a finite input list $X=(x_1,\ldots,x_N)$, stack $Z^X=(Z(x_1)^\top,\ldots,Z(x_N)^\top)^\top$ using one shared network-parameter draw. Independent draws at different inputs would define a different joint law.
\begin{theorem}[Finite-input consistency]\label{th:process}
Under the independent-layer Gaussian model, exact joint GMC is consistent under restriction, permutation, and repeated inputs. Its finite-dimensional laws define a vector-valued Gaussian process at every layer.
\end{theorem}
\begin{proof}
The first-layer mean and covariance kernel are $m_1(x)=\E(W_0x+b_0)$ and $C_1(x,x')=\Cov(W_0x+b_0,W_0x'+b_0)$, independent of the finite list. Inductively, activation means and pair covariances depend only on the corresponding one- and two-input Gaussian marginals. Fresh shared parameters therefore define common next-layer moments. Their block covariance is positive semidefinite since
\[
 \sum_{a,b}h_a^\top\Cov(Y(x_a),Y(x_b))h_b
 =\Var\!\left(\sum_a h_a^\top Y(x_a)\right)\geq0.
\]
Moment-matched Gaussian marginals consequently commute with restriction and permutation. Repeated inputs have zero mean and variance of their difference. Kolmogorov extension gives the consistent process, and induction completes the proof.
\end{proof}
For independent parameter entries, total covariance gives
\begin{equation}\label{th:eq:crossinput}
 C_{\rm next}(x,x')=MS(x,x')M^\top+
 \diag\!\{V[\diag S(x,x')+u(x)\odot u(x')]+v\}.
\end{equation}
Here $S(x,x')=\Cov(A(x),A(x'))$ need not be symmetric, and shared bias variance appears in every block. Indeed the conditional covariance of output coordinates $o,p$ is $\1_{o=p}\{\sum_iV_{oi}A_i(x)A_i(x')+v_o\}$; taking expectations proves the formula.

The stacked parameters $W^X=I_N\otimes W$, $b^X=\mathbf1_N\otimes b$ are jointly Gaussian with exact repetitions. Thus Theorem~\ref{th:local} applies with local allowance $\sqrt{\tr R^X+\bures^2(K_0^X,K_0^X+R^X)}$. Since $H^X=I_N\otimes H$, its largest eigenvalue equals that of $H$: the propagation factor is unchanged, while the joint allowance depends on the number of inputs through the stacked covariances.

\section{Numerical Moment Evaluation}\label{app:numerical}
This appendix describes the covariance integration and matrix computations used to evaluate Gaussian activation moments.

\subsection{A Stable Covariance Integral}
For ReLU pairs, integrating~\eqref{eq:pair} by parts and using Plackett's identity gives
\begin{equation}\label{eq:pair-density}
 \frac{S_{ij}}{s_is_j}=\rho\Phi(a_i)\Phi(a_j)
 +\int_0^\rho(\rho-t)\phi_2(a_i,a_j;t)\,dt,
\end{equation}
where $\phi_2(a,b;t)$ is the standard bivariate Gaussian density with correlation $t$ and $\rho=\rho_{ij}$. Negative $\rho$ uses the oriented integral.
Substitute $t=\sin\theta$ into the integral in~\eqref{eq:pair-density}. The density factor $\sqrt{1-t^2}$ cancels against the Jacobian, giving
\begin{equation}
 \frac{S_{ij}}{s_is_j}=\rho\Phi(a_i)\Phi(a_j)
 +\frac1{2\pi}\int_0^{\arcsin\rho}(\rho-\sin\theta)
 \exp\left[-\frac14\left\{\frac{(a_i-a_j)^2}{1-\sin\theta}
 +\frac{(a_i+a_j)^2}{1+\sin\theta}\right\}\right]d\theta.
 \label{app:eq:angle}
\end{equation}
The exponent is a sum of nonnegative terms with a minus sign. This avoids subtracting nearly equal terms in $a_i^2-2ta_ia_j+a_j^2$ near perfect correlation. Interior Gauss--Legendre nodes avoid the endpoints. Negative correlation uses the negative integration interval without changing the formula.

For centered coordinates, direct integration gives
\begin{equation}
 \frac{S_{ij}}{s_is_j}=\frac\rho4+
 \frac{\rho\arcsin\rho+\sqrt{1-\rho^2}-1}{2\pi}.
 \label{app:eq:centered}
\end{equation}
To obtain the endpoint expressions for nonzero means, let $a=a_i$, $b=a_j$, and integrate products of two scalar rectifiers. For $\rho=1$,
\begin{equation}
 \frac{\E[(Z_i)_+(Z_j)_+]}{s_is_j}
 =(1+ab)\Phi(\min(a,b))+\max(a,b)\phi(\min(a,b)).
 \label{app:eq:positivecorr}
\end{equation}
Indeed, both coordinates are positive when $T>\max(-a,-b)$ and their product is $(a+T)(b+T)$. For $\rho=-1$, the product is positive on $-a<T<b$, so it vanishes when $a+b\le0$. When $a+b>0$,
\begin{equation}
 \frac{\E[(Z_i)_+(Z_j)_+]}{s_is_j}
 =(ab-1)\{\Phi(b)-\Phi(-a)\}+b\phi(a)+a\phi(b).
 \label{app:eq:negativecorr}
\end{equation}
Subtracting $u_i u_j$ recovers the covariance. Equations~\eqref{app:eq:centered}--\eqref{app:eq:negativecorr} provide independent analytic checks for zero mean and rank-deficient inputs.

\subsection{Marginal Variance and Matrix Arithmetic}
For a scalar marginal with $s>0$, write $a=m/s$, $p=\Phi(a)$, and $\lambda=\phi(a)/p$. Conditional on $Z>0$,
\[
 \mu_+=m+s\lambda,\qquad v_+=s^2(1-a\lambda-\lambda^2).
\]
The activated moments can then be evaluated as
\begin{equation}
 u=p\mu_+,\qquad S_{ii}=p v_++p(1-p)\mu_+^2.
 \label{app:eq:conditionalvariance}
\end{equation}
This avoids subtracting two quantities of order $m^2$ when the input variance is small and the positive mean is large. Deterministic marginals are treated separately; tail ratios require stable normal-tail evaluation.

The image experiments start Gauss--Legendre integration at order 16 and double unresolved pairs through order 128. The stopping comparison is
\[
 |S_{ij}^{(2Q)}-S_{ij}^{(Q)}|
 \le 10^{-10}+10^{-8}\sqrt{S_{ii}S_{jj}}.
\]
Successive-order differences monitor convergence of individual pair integrals. Covariances are symmetrized and negative eigenvalues are clipped to zero when needed. The anchor is formed directly from~\eqref{th:eq:K} to avoid subtracting nearly equal covariance matrices. Eigenvalue decompositions compute the Bures term.

Successive-order differences estimate integration convergence. In the numerical recurrence~\eqref{th:eq:numrecurrence}, the required $\varepsilon_k$ is the distance from the exact moment Gaussian of the actual incoming numerical law to the returned law. A verified numerical evaluation must upper-bound this distance, including quadrature, matrix repair, and arithmetic errors, and initialize $\widehat B_1$ to include first-layer rounding. All experiments use floating-point arithmetic. Integration sensitivity is assessed by order doubling and independent reference repeats.

\section{Controlled-Network Protocol}\label{app:controlled-protocol}
For each $h,K$ and seed in $\{101,202,303\}$, initialize NumPy with $(\mathrm{seed},h,K,419)$. Dimensions are $(1,h,\ldots,h,1)$ with $K$ hidden widths; Gaussian mean matrices are rescaled to operator norm 0.8 and mean biases drawn from $\N(0,0.15^2)$. The input is one. Mean parameters are shared across $\tau,\rho$ for a fixed $(h,K,\mathrm{seed})$, but not nested across depth. The common-factor noise law is given in Appendix~\ref{app:new-experiment-protocol}; blocks are fresh across layers.

Exact one-input marginals are simulated conditionally on activations, avoiding a random weight matrix per draw. For weight and bias standard deviations $S_W,s_b$, centered conditional output noise is
\[
 \sqrt{1-\rho}\,\diag\!\left(\sqrt{(S_W\odot S_W)(a\odot a)+s_b\odot s_b}\right)\xi
 +\sqrt\rho\,(S_Wa+s_b)H,
\]
with fresh independent standard Gaussian $\xi,H$. Reference seeds use the tuple
\[
(904119,h,K,i_\tau,i_\rho,\mathrm{seed},\mathrm{stream}),
\]
with zero-based grid indices and streams $0,1$. Prefixes of 4,096 and 16,384 of each 65,536-draw stream give nested resolution controls.

For sorted reference samples $y_{(i)}$ and a continuous Gaussian $\N(m,\sigma^2)$, set $z_i=\Phi^{-1}(i/n)$ and $\mu_i=n\{\phi(z_{i-1})-\phi(z_i)\}$, with infinite endpoints and zero density there. Monotone quantile integration gives
\begin{equation}\label{eq:controlled-quantile}
 W_2^2\!\left(n^{-1}\sum_i\delta_{y_i},\N(m,\sigma^2)\right)
 =n^{-1}\sum_i(y_{(i)}-m-\sigma\mu_i)^2
  +\sigma^2\left(1-n^{-1}\sum_i\mu_i^2\right).
\end{equation}
This follows by integrating $\Phi^{-1}$ binwise and using its unit second moment. We average the two reference-to-Gaussian distances; reference-repeat $W_2$ compares sorted streams. Neither removes population sampling error.

The median normalized reference-repeat distances at the three counts are 0.0450, 0.0234, and 0.0125. Between the two largest counts the median/95th-percentile score changes are 0.00499/0.0325, with maximum 0.587 at $h=8,K=8,\tau=0.5,\rho=1$, seed 303. Its final repeat distance is 1.839 and GMC standard deviation 1.204; this unresolved tail-sensitive cell remains in all summaries. Empirical distances below allowances do not prove population coverage.

Primary ReLU quadrature starts at 16 and doubles through 128 with absolute/relative tolerances $10^{-10},10^{-8}$; the comparison starts at 64 and doubles through 512 with tolerances $10^{-13},10^{-11}$. Every pair meets its successive-order criterion. Maximum final-Gaussian and refined-allowance changes are $1.3162\times10^{-11}$ and $6.0080\times10^{-10}$.

\section{Protocol for the Sharpness and Averaging Studies}\label{app:new-experiment-protocol}
The three seed identifiers are 101, 202, and 303. Exact-network reference streams use independent NumPy seed sequences; nested reference sizes use prefixes, rather than independent replicates. Gaussian mean templates are generated from independent standard-normal matrices and rescaled to the declared operator norms. All grids and source-state hashes are fixed before execution, and all grid cells are retained.

For the conditional study, weight and bias noise have the structured form
\[
 \delta W=\frac{\tau}{\sqrt d}
       \{\sqrt{1-\rho}\,E+\sqrt\rho\,H B\},\qquad
 \delta b=\sigma_b\{\sqrt{1-\rho}\,\xi+\sqrt\rho\,H\mathbf1\},
\]
where the entries of $E$, the entries of $\xi$, and $H$ are independent standard Gaussians. They are independent of the input and fresh at every network layer. The deterministic shared-factor matrix $B$ is all ones. This construction includes within-layer weight--bias correlation. Conditional on the activated input $a$, independent output noise has variance $(1-\rho)\{\tau^2\|a\|^2/d+\sigma_b^2\}$ per row and common-factor coefficient $\sqrt\rho\{\tau B a/\sqrt d+\sigma_b\mathbf1\}$. This conditional simulation samples the exact one-input network law without materializing a random weight matrix per draw.

The isotropic, shared-factor, and partial-factor families have scalar output, $m=0$, $C=I$, $M=0$, zero bias, and $\tau=1$, with $\rho=0,1,0.5$, respectively. The two-output nonzero-mean and weight--bias-correlation families have $C=\operatorname{diag}(\operatorname{linspace}(0.25,2,d))$, input mean equally spaced from $-0.5$ to $0.5$, mean-weight norm 0.7, bias means $(-0.1,0.1)$, $\tau=0.4$, and $\sigma_b=0.2$. Their correlations are zero and 0.5, respectively. The four-output anisotropic family has variances geometrically spaced from 0.05 to 2, mean-weight norm 0.4, zero input and bias means, $\tau=1$, and independent parameter entries. The four-output singular-input family has $C=(d/2)QQ^\top$ for two orthonormal columns $Q$, input means sampled from $\N(0,0.1^2)$, mean-weight norm 0.4, zero mean bias, $\tau=0.6$, $\rho=0.5$, and $\sigma_b=0.1$.

Depth networks have $K$ closure maps, with hidden width $h$ before a scalar final map. Identity networks use identity at every map. Mixed networks alternate identity and ReLU, beginning with identity, except that a one-map mixed network uses ReLU. Exact initial Gaussian draws are produced by an independent Gaussian bias layer. The primary ReLU quadrature starts at order 16 and doubles through 128, with absolute and relative tolerances $10^{-10},10^{-8}$. The comparison starts at 32 and doubles through 256 with tolerances $10^{-12},10^{-10}$. The same Gaussian parameter contractions are used for the two trajectories.

Conditional Gaussian integrations use independently scrambled Sobol points transformed by the inverse standard-normal CDF. The target covariance is computed from parameter moments. Bures distances use positive-semidefinite eigenvalue square roots; negative eigenvalues at floating-point roundoff scale are clipped. The analytic fluctuation calculation uses Gaussian fourth moments, with numerical covariance support identified at relative scale $10^{-12}$ against the larger of one and the largest eigenvalue. We assess sensitivity to scrambling, integration count, covariance eigenvalue adjustments, and moment quadrature.

\section{Mixture Baseline and Validation Settings}
\label{app:repro}
Adams GMM propagates Gaussian mixtures, compresses them when required, and replaces each Gaussian input component with a finite signature before the next activated random affine map. Conditional on a signature point, that random affine map is Gaussian. If $c_k$ and $s_k$ bound the compression and signature errors, respectively, a valid recurrence is
\begin{equation}
 B^{\rm A}_{k+1}=L_k(B^{\rm A}_k+c_k+s_k).
 \label{app:eq:adamsbound}
\end{equation}
Here $c_k$ bounds compression distance and $s_k$ bounds distance from the compressed mixture to its signature. Conditional on each signature point, the fresh affine parameter map is exactly Gaussian, so Lemma~\ref{lem:propagation} and a triangle inequality give~\eqref{app:eq:adamsbound}. ReLU and identity use $\ell_k=1$; general activations use~\eqref{eq:layerfactor}. GMC replaces these operations by its exact moment Gaussian and local allowance $\eta_k$.

\emph{Versioned grid-signature implementation.}
The experiments use our NumPy implementation of the grid-signature and means-clustering construction in Algorithms~1--3 of \citet{adams2026}, released in the accompanying supplement as version 1.1.0. The following numerical choices fix the implementation used for every reported configuration.

For a component $\mathcal N(m,\Sigma)$, write $\Sigma=V\operatorname{diag}(\lambda)V^\top$ with eigenvalues in descending order. Each one-dimensional standard-normal grid of size $n\leq128$ starts at the mid-quantiles $\Phi^{-1}\{(j-1/2)/n\}$. We update its nodes to the Gaussian conditional means of their midpoint Voronoi cells, symmetrize the nodes, and stop at maximum node change below $10^{-12}$ or 2,000 iterations. Gaussian CDF and density differences give the cell probabilities and squared distortions $d_n$ by interval integration. 

For a per-component budget $B$, integer dynamic programming minimizes $\sum_j\lambda_jd_{n_j}$ subject to $\prod_jn_j\leq B$. At each budget state it examines $n_j=1,\ldots,b$, takes the first minimum, and passes residual budget $\lfloor b/n_j\rfloor$ to the next axis. This at-most-$B$ convention can use fewer than $B$ Cartesian points, rather than requiring the product to equal $B$. Nodes are transformed by $m+V\operatorname{diag}(\sqrt\lambda)z$, and their weights are products of the one-dimensional cell probabilities times the component weight. Zero eigenvalues are omitted; positive eigenvalues are retained without rank truncation. Repeated eigenspaces use NumPy's eigenvector convention.

Compression starts at the first component mean and successively adds the mean farthest from the selected centers, with first-index tie resolution. Euclidean Lloyd iterations assign means to their nearest centers and update unweighted centers, stopping at unchanged assignments or 50 iterations. Empty clusters retain their previous centers during iteration and are omitted from the returned mixture. Each occupied cluster is then replaced by its probability-weighted mean and total covariance, including the between-mean term. Compression occurs before each signature; the final affine mixture is retained without another compression.

These choices specify our implementation of the grid branch. The published cross-shaped alternative is outside this comparison. Our reported baseline allowance uses the feasible original-component-to-assigned-cluster Gaussian coupling cost, instead of solving the component-transport linear program, and the factor $\sqrt{\lambda_{\max}(\E W^\top W)}$ from Lemma~\ref{lem:propagation}. These choices affect the evaluated allowance and its computation; the cluster moments and signature construction determine the returned mixture law.

Reported warm construction times exclude one-time construction and caching of the one-dimensional grids and initialization of reused layer-parameter constants. Every candidate is warmed before timing. Covariance decomposition, grid allocation, compression, signature propagation, and the native allowance work for each input remain inside the construction timer. Data loading, training, reference generation, and scoring are separate. This timing scope is shared by the validation cap and the test-time comparisons.

The complete Adams validation candidate set is
\begin{align*}
 (B,C)\in\{&(1,1),(4,1),(4,5),(10,1),(10,5),(16,1),(16,5),\\
 &(16,32),(32,1),(32,5),(64,1),(64,5),(128,1),(128,5)\}.
\end{align*}
Here $B$ is the per-component signature budget and $C$ the mixture compression cap. Actual final component count can exceed $C$ because the final signature expansion occurs after compression. Selections are data set-specific and appear in Section~\ref{sec:classification-five}. Ties in validation objective are resolved by constrained resource and then configuration identifier. 

The full validation grid contains 115 family/configuration/data-set records in the supplement; Figure~\ref{fig:validation-tradeoff} displays every setting, including those outside the cap. Within-family nondominated lines connect evaluated settings only, without interpolating unevaluated configurations.

\section{Additional Experimental Details}\label{app:five-protocol}
\subsection{Scalar Population Integration}\label{app:scalar-numerics}
For the width family, the CDF is $F_n(y)=\E\Phi(y/\sqrt{V_n})$, with $nV_n\sim\chi_n^2$. A Gauss--Legendre rule integrates in log variance between chi-squared quantiles at probabilities $10^{-14}$ and $1-10^{-14}$. For normalized identity output $(Y_\epsilon-1)/\epsilon$, conditioning on $T=t$ gives mean $t$ and variance $(1+\epsilon t)^2+1$; its CDF uses Gauss--Hermite integration. The positive-margin ReLU CDF is split at $t=-1/\epsilon$, includes the negative-input probability analytically, and integrates the positive part on $|t|\leq12$. Inverse-CDF bisection uses 46 iterations, and quantile squared differences use Gauss--Legendre orders 512 and 1024, with the same CDF integration orders. The threshold distance is analytic.

The three seed identifiers 101, 202, and 303 produce independent Monte Carlo reference streams of 1,048,576 draws, with nested prefixes of 16,384, 65,536, and 262,144 draws. Identity and positive-margin ReLU use paired random streams. Rate summaries use the numerical population distances.
\begin{table}[!htbp]
\centering\footnotesize
\begin{tabular}{rrrrrr}
\toprule
$\tau$ & $\rho$ & Distance/SD & Repeat/SD & Bound/SD & Bound range \\
\midrule
0.02 & 0.0 & 0.0080 & 0.0101 & 0.188 & [0.020,0.53] \\
0.02 & 0.5 & 0.0112 & 0.0094 & 0.201 & [0.021,0.55] \\
0.02 & 1.0 & 0.0140 & 0.0099 & 0.225 & [0.021,0.62] \\
0.15 & 0.0 & 0.0227 & 0.0120 & 1.085 & [0.189,1.90] \\
0.15 & 0.5 & 0.0885 & 0.0109 & 1.072 & [0.185,2.45] \\
0.15 & 1.0 & 0.1515 & 0.0143 & 1.236 & [0.197,3.49] \\
0.50 & 0.0 & 0.0812 & 0.0139 & 2.962 & [0.538,7.86] \\
0.50 & 0.5 & 0.3812 & 0.0433 & 2.820 & [0.536,24.19] \\
0.50 & 1.0 & 0.6298 & 0.0678 & 3.108 & [0.602,41.19] \\
\bottomrule
\end{tabular}
\caption{Complete all-ReLU scalar-output grid, with 24 networks per row: two widths, four closure counts, and three mean-network seeds. Numeric columns use each network's GMC output standard deviation; displayed summaries are medians except for the final range. Tail-sensitive cases remain included.}\label{tab:controlled-grid}
\end{table}

\subsection{Classifier Training, Selection, and Scoring}
All three seed identifiers are 0, 1, and 2. Training and validation splits use seed 20260913; class-balanced official-test subsets use seed 20260914. Within those arrays, benchmark validation, fidelity, and stress subsets use seeds 202610141, 202610142, and 202610143, respectively. Validation and test source-index namespaces are separate, and no test label or test approximation score selects a method configuration. Stochastic evaluation seeds are generated by NumPy seed sequences containing $(20261014,\text{data set},\text{training seed},\text{split},\text{input position},\text{stream},\text{repetition})$. Reference streams, construction draws, and scoring draws use distinct stream identifiers. The two sample-based families share their construction seed at a given source count; counts across separate network-sampling calls are not asserted to be nested.

Training uses independent zero-mean Gaussian priors, with weight prior standard deviation $\sqrt{2/d}$ and bias prior standard deviation one. Posterior standard deviations are softplus-transformed parameters with floor $10^{-6}$ and initialized at 0.05 times the weight-prior scale (bias standard deviation 0.05). A single local-reparameterization likelihood draw per example gives the training objective; the validation generator is reset separately and does not consume training random numbers. The chosen checkpoint minimizes predictive validation NLL; training stops after ten nonimproving validation checks or the epoch limit. Optdigits validates every five epochs, and the other data sets every two. Dataset-native pixels and labels are retained. KMNIST resources are checksum-verified copies of the official IDX files; CIFAR-10 uses losslessly decoded creator-organization data set copies with recorded content checksums. The existing three-data set training posteriors are preserved.

Selection and timing follow Section~\ref{sec:classification-five}. On one fixed validation input per posterior, GMC moments and its basic allowance agree with the existing propagation implementation; tighter ReLU quadrature checks sensitivity. Contrast directions and empirical/continuous Gaussian scoring use the same inputs and projections across methods; independent stochastic constructions are scored separately.

All classifier references sample exact one-input marginal transitions by local Gaussian reparameterization. Different inputs use independent noise, so the experiment evaluates within-input activation and output covariance. It does not evaluate the joint-input function-path extension in Appendix~\ref{app:process}.

\FloatBarrier
\subsection{Additional Classifier Summaries}
Tables~\ref{tab:five-repeat} and~\ref{tab:stochastic-spread} report independent reference-repeat scales and repeated stochastic construction/scoring for the same selected laws.

\begin{table}[!htbp]
\centering\small
\begin{tabular}{lrrr}
\toprule
Dataset & Raw SW$_2$ & Contrast SW$_2$ & Probability $\ell_1$ \\
\midrule
MNIST & $0.040\pm0.002$ & $0.041\pm0.003$ & $0.0022\pm0.0001$ \\
Fashion-MNIST & $0.037\pm0.002$ & $0.037\pm0.002$ & $0.0037\pm0.0002$ \\
Optdigits & $0.025\pm0.003$ & $0.026\pm0.003$ & $0.0025\pm0.0004$ \\
KMNIST & $0.037\pm0.008$ & $0.039\pm0.008$ & $0.0054\pm0.0012$ \\
CIFAR-10 & $0.016\pm0.003$ & $0.016\pm0.003$ & $0.0057\pm0.0011$ \\
\bottomrule
\end{tabular}
\caption{Independent exact-network reference-repeat scales. Distances average the fidelity subset and probability discrepancy averages the full prediction subset. These diagnostics are reported without subtraction from candidate scores.}\label{tab:five-repeat}
\end{table}
\begin{table}[!htbp]
\centering\footnotesize
\begin{tabular}{lrrr}
\toprule
Method & Median SW/scale SD & 90th pct. SD & Median prob. SD \\
\midrule
Conditional Sobol & 0.00043 & 0.00082 & 0.00053 \\
Fitted Gaussian & 0.00116 & 0.00233 & 0.00096 \\
Direct MC & 0.00094 & 0.00184 & 0.00104 \\
\bottomrule
\end{tabular}
\caption{Repeated stochastic construction and scoring at the 16,384-draw reference resolution. Each of 300 fixed posterior/input pairs has three independent repetitions. Columns summarize within-pair sample standard deviations: median and 90th percentile of raw sliced distance divided by the fixed target vector output scale, then median predictive-probability discrepancy spread. Candidate integration is repeated as well, so these values include both construction and scoring randomness; they do not isolate pure construction variance.}\label{tab:stochastic-spread}
\end{table}

\FloatBarrier
\subsection{Full-Dimensional Empirical Transport}\label{app:full-w2-protocol}
The follow-up takes the first fidelity-array position in each class, shared across methods and training seeds. Continuous laws supply independent 2,048-point clouds using seeds $(20261014,8402,\text{data set},\text{training seed},\text{input},\text{method})$; direct MC uses a seeded permutation of its retained support. Counts 512 and 1,024 use nested prefixes, including the corresponding prefixes of the two 4,096-draw references. No approximation is refitted. Thus the largest MC calculation uses its complete law, while smaller counts restrict support without replacement.

SciPy's square linear-assignment solver minimizes squared Euclidean cost. We divide by the count, take the square root, then average distances to the two references. Checks recover brute-force assignments on seven points, zero distance under permutation, translation norms, and orthogonal invariance. Every assignment is a permutation with directly verified matched cost; same-cloud sliced scores do not exceed full scores. These double-precision scoring checks are separate from construction/integration timing. Main-text sample-count reductions and reference-repeat scales quantify the remaining sampling effect; exact empirical assignment is not population $W_2$.

\bibliography{references}

\end{document}